\PassOptionsToPackage{table}{xcolor}
\documentclass[10pt]{article}
\usepackage{yalenlp}
\usepackage{fontawesome5}
\usepackage[skins]{tcolorbox}
\usepackage{mathtools,amsthm,bm,array,multirow,enumitem,placeins,mdframed}
\definecolor{referenceGold}{HTML}{00356B}
\definecolor{rqBackground}{HTML}{F1EFFA}
\newtcolorbox{experimentcallout}[1]{%
  enhanced, colback=rqBackground, colframe=black,
  boxrule=0.7pt, arc=2pt, outer arc=2pt,
  left=8pt, right=8pt, top=7pt, bottom=5pt,
  before skip=11pt, after skip=8pt,
  title={#1}, fonttitle=\bfseries\small,
  colbacktitle=black, coltitle=white,
  attach boxed title to top left={xshift=9pt,yshift=-\tcboxedtitleheight/2},
  boxed title style={boxrule=0pt,arc=1pt,left=5pt,right=5pt,top=2pt,bottom=2pt}}
\newenvironment{experimentfindings}{%
  \begin{mdframed}[hidealllines=true,leftline=true,linewidth=2pt,
    linecolor=black!50,backgroundcolor=black!7,
    innerleftmargin=5pt,innerrightmargin=5pt,
    innertopmargin=4pt,innerbottommargin=4pt,skipabove=7pt,skipbelow=7pt]
  \noindent\textbf{Findings.}\enspace\ignorespaces
}{\end{mdframed}}
\newcounter{researchquestion}
\newcommand{\researchquestion}[1]{%
  \stepcounter{researchquestion}%
  \begin{experimentcallout}{RQ\arabic{researchquestion}}
    \raggedright #1
  \end{experimentcallout}%
}

\newcommand{\R}{\mathbb{R}}
\newcommand{\K}{\mathcal{K}}
\newcommand{\A}{\mathcal{A}}
\newcommand{\detach}{\mathsf{StopGrad}}
\newcommand{\ind}{\mathbb{I}}
\newcommand{\norm}[1]{\lVert #1\rVert}

\newtheoremstyle{fortetheorem}
  {4pt}{4pt}{\itshape}{}{\bfseries}{.}{0.5em}{}
\theoremstyle{fortetheorem}
\newtheorem{theorem}{Theorem}[section]

\theoremstyle{definition}

\definecolor{theoremBackground}{HTML}{F2F6FA}
\definecolor{definitionBackground}{HTML}{F1F8F4}
\mdfdefinestyle{statementbox}{%
  hidealllines=true, innerleftmargin=7pt, innerrightmargin=7pt,
  innertopmargin=3pt, innerbottommargin=4pt,
  skipabove=7pt, skipbelow=7pt, splittopskip=7pt,
  backgroundcolor=theoremBackground}
\surroundwithmdframed[style=statementbox]{theorem}
\surroundwithmdframed[style=statementbox]{lemma}
\surroundwithmdframed[style=statementbox]{proposition}
\surroundwithmdframed[style=statementbox]{corollary}
\surroundwithmdframed[style=statementbox,backgroundcolor=definitionBackground]{definition}
\surroundwithmdframed[style=statementbox,backgroundcolor=definitionBackground]{assumption}

\usepackage[tt=false,type1=true]{libertine}
\newcommand{\titlefont}{\fontsize{15}{17}\selectfont\bfseries}
\renewcommand{\lablogo}{}
\fancypagestyle{fortefirst}{\fancyhf{}
\fancyfoot[C]{\thepage}}
\definecolor{ICTOrange}{HTML}{F57C00}
\newcommand{\ucas}{\textsuperscript{\textcolor{YaleBlue}{\textbf{\textit{1}}}}}
\newcommand{\ict}{\textsuperscript{\textcolor{ICTOrange}{\textbf{\textit{2}}}}}
\newcommand{\person}[3]{\href{https://openreview.net/profile?id=\string~#2}{\textcolor{black}{\textbf{#1}}}#3}
\newcommand{\supmark}[1]{\textsuperscript{#1}}
\title{Learn Only What Helps: Task-Prioritized Distillation\\
from Heterogeneous Teachers for 2D Molecular Property Prediction}
\author{%
\person{Yujie Zhong}{Yujie_Zhong4}{\ucas}\qquad
\person{Zhiyong Yang}{Zhiyong_Yang1}{\ucas\supmark{*}}\qquad
\person{Shilong Bao}{Shilong_Bao1}{\ict}\qquad
\person{Zitai Wang}{Zitai_Wang1}{\ict}\\[3pt]
\person{Qianqian Xu}{Qianqian_Xu2}{\ict}\qquad
\person{Qingming Huang}{Qingming_Huang2}{\ucas\supmark{*}}\\[7pt]
{\small\ucas\,School of Computer Science and Technology, University of Chinese Academy of Sciences, Beijing, China}\\
{\small\ict\,State Key Laboratory of AI Safety, Institute of Computing Technology, Chinese Academy of Sciences, Beijing, China}\\[6pt]
\supmark{*}Corresponding authors\qquad
\raisebox{-1.25pt}{\includegraphics[height=9pt]{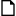}}\,\href{https://openreview.net/forum?id=1HbtexNVt0}{ICLR 2027}\qquad
\textcolor{YaleBlue}{\faGithub}\,\href{https://github.com/yuuu37/FORTE}{FORTE}}
\date{}
\definecolor{BgPrimary100}{HTML}{F4F4FC}
\newenvironment{forteabstract}{\begin{tcolorbox}[colback=BgPrimary100,colframe=BgPrimary100,arc=2mm,boxrule=0pt,boxsep=0pt,left=12pt,right=12pt,top=9pt,bottom=9pt,before skip=8pt,after skip=10pt]
{\centering\large\bfseries Abstract\par}\vspace{3pt}
\fontsize{10}{11.5}\selectfont\ignorespaces}{\par\end{tcolorbox}}
\begin{document}
\maketitle
\thispagestyle{fortefirst}
\begin{forteabstract}
Accurate molecular property prediction (MPP) can benefit from heterogeneous molecular representations that encode complementary structural and chemical information. Yet obtaining such representations often requires additional molecular views or computations that are costly or impractical for large-scale screening. Knowledge distillation (KD) provides a natural way to transfer such supervision to a 2D graph student during training while retaining efficient 2D-only inference. However, existing multi-teacher KD methods largely focus on how to combine supervision from multiple teachers, but overlook whether a given teacher signal helps the downstream objective at a given student update. We argue that this is particularly significant for heterogeneous molecular teachers: differences in gradient magnitude can cause some teachers to dominate the shared update, while directional disagreement can make even a properly scaled teacher interfere with task descent. To address this challenge, we propose First-Order Routing of Teacher Expertise (FORTE), which reframes heterogeneous distillation as a task-prioritized routing problem rather than a teacher aggregation problem. Instead of assigning supervision to all available teachers, FORTE uses the downstream task gradient to determine both whether a teacher update is admissible and how strongly it should influence the student. Compatible teachers are routed through and a null route abstains when none qualifies, yielding an auxiliary update that is both aligned with and bounded by the task gradient. Theoretically, we show that, under the stated assumptions, FORTE improves the convergence bounds for the supervised downstream objective over conventional teacher aggregation, yielding a smaller sufficient iteration budget. Experimental results over a wide range of benchmarks show consistent improvements in both classification and regression, demonstrating the effectiveness and generality of our proposed method.

\end{forteabstract}
\noindent\begin{minipage}{\linewidth}
\includegraphics[width=\linewidth]{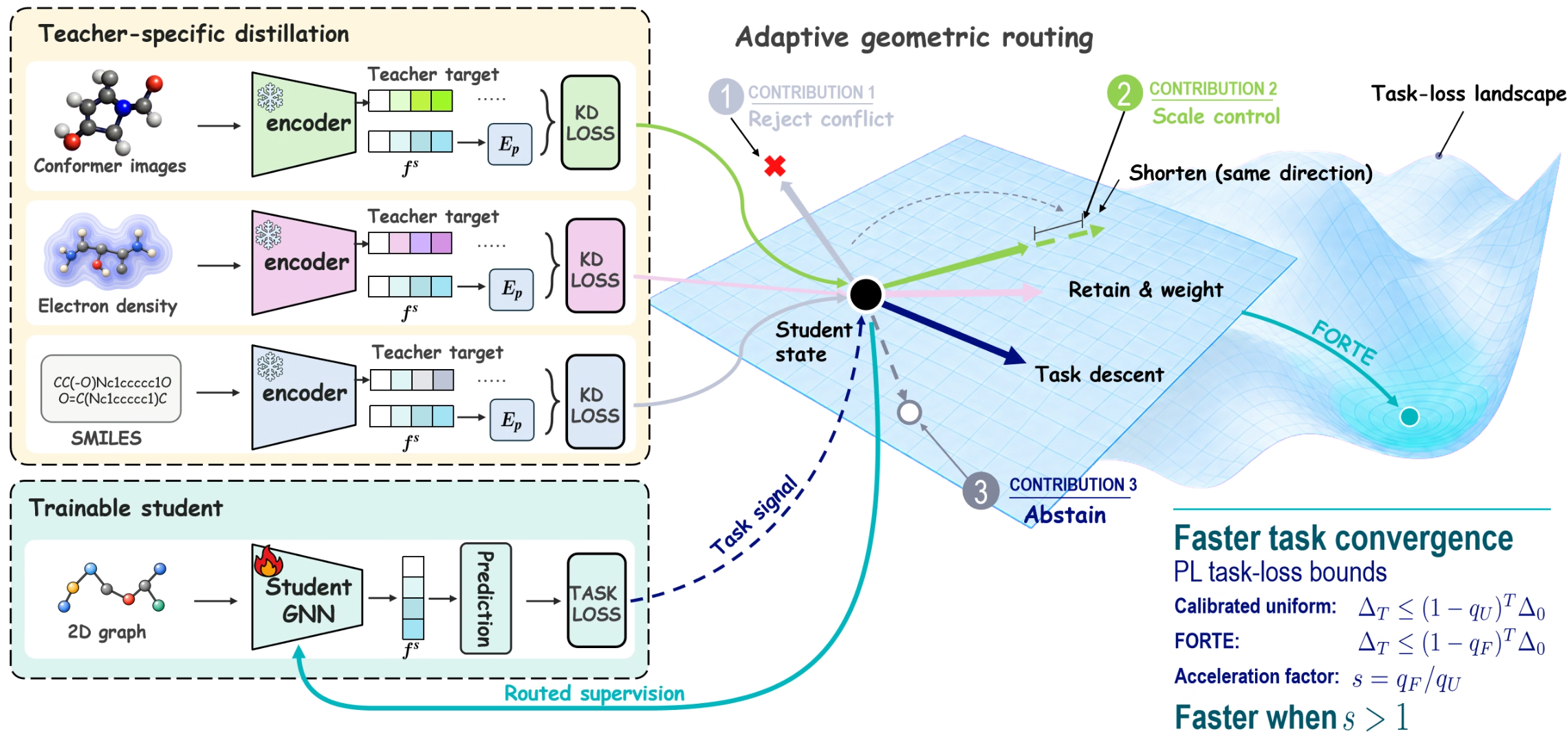}\par
\captionof{figure}{FORTE uses the task gradient as a geometric reference in student representation space, rescaling teacher gradients without rotating them and excluding directions outside the task-compatible half-space before combining the retained gradients. Under the stated assumptions, this geometry removes the residual error term of raw uniform weighting and yields a tighter convergence bound than normalized uniform weighting when the derived speedup factor exceeds one.}
\label{fig:forte-overview}
\end{minipage}
\clearpage
\setlength{\emergencystretch}{2em}
\renewcommand{\rmdefault}{ptm}\renewcommand{\sfdefault}{phv}\normalfont
\captionsetup{labelfont=normalfont,skip=6pt}
\section{Introduction}
\label{sec:introduction}

Molecular property prediction has become an important component of modern molecular discovery, allowing large collections of candidate molecules to be evaluated computationally before more expensive experimental studies. Recent advances in molecular representation learning have substantially improved predictive performance across a broad range of tasks \citep{zheng2025llm4sd,li2025gicl,feng2025mcrt,hong2026himnet,suryanarayanan2026multiview}. As these models are increasingly used for large-scale screening, however, their practical value depends not only on predictive accuracy, but also on the information required to make each prediction.

This consideration creates a fundamental trade-off in molecular representation. Two-dimensional molecular graphs are readily available from molecular connectivity and can be processed efficiently by graph neural networks, making them particularly attractive for large-scale deployment \citep{gilmer2017neural,xu2019powerful}. Recent studies show that knowledge learned from 3D denoising and electron-density representations can improve molecular representation learning \citep{cho2023denoisers,xiang2025edg}. However, obtaining accurate 3D conformations for every candidate can be computationally expensive at scale \citep{cho2023denoisers}. A desirable model should consequently benefit from rich molecular information during training without making that information a requirement at deployment. This motivates a training-rich, inference-light setting in which additional molecular views improve the learner while the final predictor continues to operate on 2D graphs alone.

Knowledge Distillation (KD) offers a direct way to realize this setting. A model trained on a richer molecular view can serve as a teacher, transferring useful knowledge to a 2D student that is retained at inference time \citep{hinton2015distilling,romero2015fitnets}. The availability of several molecular views naturally suggests extending this idea to multiple teachers. At first glance, this seems advantageous: each teacher may contribute information that is absent from the others. The difficulty is that these sources of supervision ultimately act on the same student, and their influence on learning can be very different.

\begin{figure}[t]
    \centering
    \includegraphics[width=\textwidth]{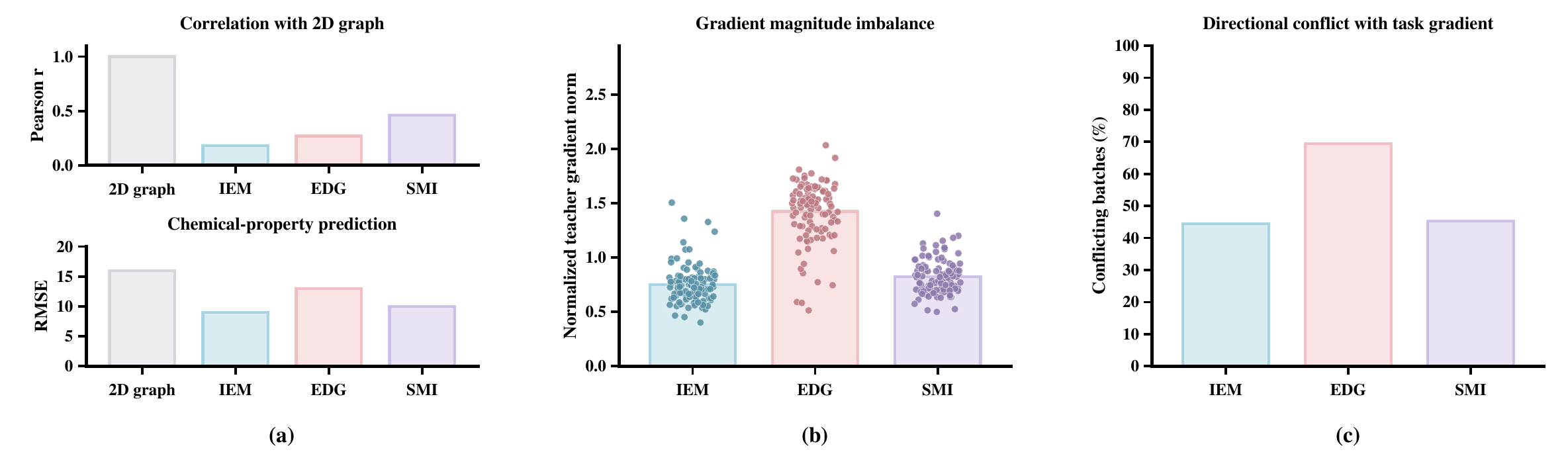}
    \caption{(a) Modality correlations and property-prediction errors, (b) average normalized gradient magnitudes, and (c) teacher--task conflicts on SIDER. The three teachers are the multi-view 3D image model IEM, the electron-density-aware structural-image model EDG, and the ChemBERTa-based SMILES sequence model SMI, whose gradients exhibit both scale imbalance and directional conflict.}
    \label{fig:heterogeneous-teacher-motivation}
\end{figure}

This difference is not merely a matter of assigning better weights. As illustrated in Figure~\ref{fig:heterogeneous-teacher-motivation}, heterogeneous teachers can induce gradients with substantially different magnitudes, allowing one source of supervision to dominate the update regardless of its relevance to the downstream task. More importantly, even a properly scaled teacher can still push the student in a direction that conflicts with the task objective. This rules out some naive solutions for teacher aggregation. For example, equal weighting ignores both issues, while gradient-magnitude normalization addresses only the first \citep{you2017learning,chen2018gradnorm,yu2020gradient}. Thus, the central difficulty of heterogeneous distillation is not that teacher knowledge is scarce, but that available knowledge is not necessarily beneficial knowledge.

This observation calls for a different view of multi-teacher distillation. Rather than asking only how several teachers should be combined, we argue that one should first determine whether a teacher should be allowed to influence the student at all. This distinction also separates our setting from conventional multi-objective optimization (MOO). MOO methods designed to balance competing objectives typically seek a compromise among them \citep{sener2018multiobjective,liu2021cagrad}, whereas heterogeneous distillation has an inherently asymmetric goal: the supervised downstream objective defines what the student is ultimately expected to solve, and teacher objectives are useful only to the extent that they support it. Teacher supervision should therefore be treated as conditional assistance to the task, rather than as an objective that must be preserved for its own sake.

Following this principle, we propose First-Order Routing of Teacher Expertise (FORTE), a task-prioritized framework for heterogeneous molecular distillation. FORTE uses the downstream task gradient as the reference for determining teacher influence. It first calibrates teacher gradients so that their scale does not dictate the optimization, then suppresses supervision that conflicts with task descent. The remaining teachers are routed according to their task-relative contribution, while a null route allows the student to disregard auxiliary supervision when there is insufficient evidence that it is useful. In this way, FORTE does not assume that every available teacher should contribute. Instead, it makes teacher influence conditional on whether that supervision supports the downstream objective.

Beyond this routing principle, we provide a theoretical characterization of its optimization behavior. Under certain conditions, FORTE directly accelerates convergence of the target downstream task relative to conventional teacher aggregation. Experiments across 12 molecular property benchmarks and 3 graph backbones show consistent improvements in both classification and regression, and our routing analysis further confirms that FORTE suppresses task-conflicting teacher contributions while retaining useful auxiliary supervision.

We position our work relative to existing methods in Appendix~\ref{sec:related-work}.

Our contributions are summarized as follows:

\begin{itemize}
    \item We identify \textbf{task compatibility} as the central criterion for heterogeneous molecular distillation and formulate teacher selection as a task-prioritized routing problem.
    \item We introduce \textbf{FORTE}, which calibrates heterogeneous teacher supervision, suppresses task-conflicting contributions, and abstains when auxiliary evidence is insufficient, while preserving 2D-only inference.
    \item We establish theoretical guarantees for the optimization behavior of FORTE and demonstrate its effectiveness across \textbf{12 molecular property benchmarks and 3 graph backbones}.
\end{itemize}

\section{First-Order Routing of Teacher Expertise (FORTE)}
\label{sec:method}

In this work, we transfer knowledge from informative but computationally expensive molecular modalities to an efficient 2D predictor. Models trained on rich modalities serve as teachers, while the student learns from their representations during training. After distillation, inference requires only information derived from the 2D molecular structure, without access to the heterogeneous teachers. The main challenge is that the task and multiple distillation losses update the same student encoder, and a teacher may be harmful when its gradient conflicts with the task gradient. We therefore propose \emph{First-Order Routing of Teacher Expertise} (FORTE), which selects teachers based on the magnitude and direction of their first-order gradients. FORTE calibrates gradient magnitudes, routes only task-compatible teacher gradients, and includes a null option to ignore all teachers when none is useful. Under the stated geometric and smoothness assumptions, FORTE admits task-convergence bounds and explicit control of current-batch scale noise.

Figure~\ref{fig:forte-overview} summarizes the training and deployment paths.

\subsection{A Naive Method for Multi-Teacher Distillation}
\label{sec:backbone}

\noindent\textbf{The Student Model.}
Because FORTE ultimately targets efficient inference from readily available molecular information, the student operates exclusively on 2D molecular graphs. For molecule $i$, let $\mathcal{G}_i$ denote its molecular graph and $\bm{y}_i$ its property label. The student comprises a graph encoder $f_{\bm{\theta}}$ and a task head $q_{\bm{\phi}}$. The encoder first maps the graph to a molecular embedding, after which the task head produces the property prediction:
\begin{equation}
    \bm{h}_i=f_{\bm{\theta}}(\mathcal{G}_i)\in\R^d,\qquad
    \widehat{\bm{y}}_i=q_{\bm{\phi}}(\bm{h}_i),\qquad
    \ell_i^{\mathrm{sup}}
    =\ell_{\mathrm{sup}}(\widehat{\bm{y}}_i,\bm{y}_i).
    \label{eq:student-backbone}
\end{equation}
Here, $\ell_{\mathrm{sup}}$ is the supervised prediction loss, and $\ell_i^{\mathrm{sup}}$ is its value for molecule $i$.

\noindent\textbf{The Teacher Models.}
We index the teacher encoders by $\K=\{1,\ldots,K\}$, with $K=3$ for the modalities introduced above. Each teacher is pre-trained on a distinct molecular modality and remains frozen during distillation. Given the modality-specific input $\bm{x}_{k,i}$, teacher $k$ produces the embedding
$\bm{z}_{k,i}=t_k(\bm{x}_{k,i})\in\R^{d_k}$.
Since the student and teacher encoders generally produce embeddings with different dimensions and representation spaces, their outputs cannot be aligned directly. FORTE therefore associates each teacher with a projection head
$p_{\bm{\psi}_k}:\R^d\rightarrow\R^{d_k}$,
where $\bm{\psi}_k$ denotes the trainable parameters of the projection head for teacher $k$. This head maps the student embedding into that teacher's representation space. The teacher-specific projection heads allow a single student encoder to receive supervision from multiple heterogeneous modalities.

\noindent\textbf{A Naive Multi-Teacher Distillation Objective.}
Once the student embedding has been mapped into each teacher space, a natural baseline is to combine the supervised objective with representation-matching losses from all available teachers. For an observed pair of molecule $i$ and teacher $k$, the distillation loss is defined as
\begin{equation}
    \ell_{k,i}^{\mathrm{kd}}
    =\operatorname{dist}_k\!\left(
        p_{\bm{\psi}_k}(\bm{h}_i),\bm{z}_{k,i}
    \right),
    \label{eq:teacher-objective}
\end{equation}
where $\operatorname{dist}_k$ may be instantiated as mean squared error, cosine distance, or KL divergence, depending on the form of the teacher representation. In practice, heterogeneous molecular datasets often provide only a subset of modalities for each molecule. Consequently, some teacher embeddings are unavailable and should not contribute to the corresponding training objective. We record modality availability using
$m_{k,i}\in\{0,1\}$ and define the available set $\A_i=\{k\in\K:m_{k,i}=1\}$, with $n_i=\max\{1,|\A_i|\}$ denoting the number of available teachers.  Under this scenario, a naive way to combine the supervised and distillation objectives is to assign equal weight to every available teacher:
\begin{equation}
    \ell_{\mathrm{uni},i}
    =\ell_i^{\mathrm{sup}}
    +\frac{\lambda}{n_i}\cdot
    \sum_{k\in\A_i}\ell_{k,i}^{\mathrm{kd}}.
    \label{eq:uniform-objective}
\end{equation}
Although uniform weighting provides a simple way to aggregate heterogeneous supervision, equal coefficients do not imply equal influence on optimization. The teachers having a conflict supervision signal with the task loss should be wisely ignored. This insight motivate a closer examination of the student-encoder update, which we develop in the next section.

\subsection{The Sources of Multi-Teacher Conflict}
\label{sec:sources}

To understand how uniform teacher weighting can hinder the downstream task, we examine the interaction between each distillation gradient and the supervised gradient. Although the uniform objective assigns equal loss weights to all available teachers, their actual influence is determined by the gradients applied to the shared student embedding. We therefore define the task gradient and the gradient induced by teacher $k$ as
\begin{equation}
    \bm{g}_i=\nabla_{\bm{h}_i}\ell_i^{\mathrm{sup}},
    \qquad
    \bm{u}_{k,i}=\nabla_{\bm{h}_i}\ell_{k,i}^{\mathrm{kd}}.
    \label{eq:representation-gradients}
\end{equation}
Consider a small representation-space update involving teacher $k$,
$\bm{h}_i^+=\bm{h}_i-\eta\cdot(\bm{g}_i+\lambda\cdot\bm{u}_{k,i})$.
A first-order expansion of the supervised loss gives
\begin{equation}
    \ell_i^{\mathrm{sup}}(\bm{h}_i^+)
    -\ell_i^{\mathrm{sup}}(\bm{h}_i)
    =
    -\eta\cdot\norm{\bm{g}_i}^2
    -\eta\cdot\lambda\cdot\bm{g}_i^\top\bm{u}_{k,i}
    +O(\eta^2).
    \label{eq:first-order-source}
\end{equation}
Equation~\eqref{eq:first-order-source} reveals two sources of conflict:

\begin{itemize}
    \setlength{\itemsep}{1pt}
    \setlength{\topsep}{2pt}
    \item \textbf{Magnitude Conflict.}
    The influence of teacher $k$ depends on $\norm{\bm{u}_{k,i}}$, since
    $|\bm{g}_i^\top\bm{u}_{k,i}|
    \leq\norm{\bm{g}_i}\cdot\norm{\bm{u}_{k,i}}$.
    Large differences in gradient norm can therefore allow a small number of teachers to dominate the student update.

    \item \textbf{Directional Conflict.}
    A positive inner product $\bm{g}_i^\top\bm{u}_{k,i}>0$ reinforces the decrease induced by the supervised gradient, whereas a negative inner product offsets that decrease and may lead to negative transfer.
\end{itemize}

\subsection{The Proposed Method}
\label{sec:routing}

Equation~\eqref{eq:first-order-source} not only identifies the two sources of conflict, but also suggests the order in which they should be resolved. FORTE first prevents any teacher from dominating the update through its gradient magnitude, then removes directions that conflict with the task, and finally determines whether the remaining teacher guidance is sufficiently informative to use.

\noindent\textbf{Estimate and normalize gradient magnitudes.}
Because teacher gradients are eventually combined in a shared update, their magnitudes must first be placed on a comparable scale. A norm computed from a single mini-batch, however, can be noisy and biased toward the molecules observed in that batch. FORTE therefore maintains a bias-corrected exponential moving average (EMA) of the gradient norm for each teacher. Let $n$ denote the number of valid mini-batch observations received by teacher $k$. Whenever modality $k$ appears in the current mini-batch $\mathcal B$, the estimate is updated as
\begin{equation}
    y_{k,n}
    =\frac{\sum_{i\in\mathcal B}m_{k,i}\cdot\delta_{k,i}}
           {\sum_{i\in\mathcal B}m_{k,i}},
    \qquad
    v_{k,n}=\rho\cdot v_{k,n-1}+(1-\rho)\cdot y_{k,n},
    \qquad
    \widehat{\nu}_{k,n}=\frac{v_{k,n}}{1-\rho^n},
    \label{eq:scale-ema}
\end{equation}
where $\delta_{k,i}=\norm{\bm{u}_{k,i}}$, $y_{k,n}$ is the observed mini-batch mean, and $\rho\in[0,1)$ controls the adaptation rate. If teacher $k$ is absent from a mini-batch, both its EMA state and its observation count remain unchanged.

Using the resulting scale estimate, FORTE calibrates each teacher gradient against the task gradient. Let $\zeta_i=\norm{\bm{g}_i}$, and let $\varepsilon_c>0$ be a small numerical constant that prevents division by zero. The calibration coefficient $c_{k,i}$ and the normalized teacher gradient are
\begin{equation}
    c_{k,i}
    =\detach\!\left(
        \min\!\left\{
            c_{\max},
            \frac{\zeta_i}
            {\max\{\delta_{k,i},\widehat{\nu}_{k,n},\varepsilon_c\}}
        \right\}
    \right),
    \qquad
    \bar{\bm{u}}_{k,i}=c_{k,i}\cdot\bm{u}_{k,i},
    \qquad
    q_{k,i}=\frac{\norm{\bar{\bm{u}}_{k,i}}}{\zeta_i},
    \label{eq:normalization}
\end{equation}
with $q_{k,i}=0$ when $\zeta_i=0$. The quantity $q_{k,i}$ is thus the teacher's task-relative magnitude: it states how large the calibrated teacher gradient is relative to the task gradient, and the construction guarantees $0\leq q_{k,i}\leq1$, so no teacher can exceed the task gradient in magnitude. Detaching $c_{k,i}$ further ensures that
$\nabla_{\bm{h}_i}\{c_{k,i}\cdot\ell_{k,i}^{\mathrm{kd}}\}
=\bar{\bm{u}}_{k,i}$, making $\bar{\bm{u}}_{k,i}$ the gradient used in the final update.

\noindent\textbf{Filter conflicts and compute routing scores.}
Magnitude calibration prevents a teacher from overwhelming the task update, but a well-scaled gradient can still point in a harmful direction. FORTE therefore evaluates the directional agreement between each normalized teacher gradient and the task gradient. Since $c_{k,i}$ is nonnegative, normalization preserves direction, allowing the cosine similarity to be computed from the original gradients:
\begin{equation}
    s_{k,i}
    =\frac{\bm{g}_i^\top\bm{u}_{k,i}}
           {\zeta_i\cdot\delta_{k,i}},
    \qquad
    b_{k,i}=m_{k,i}\cdot\ind[s_{k,i}>\gamma],
    \qquad
    e_{k,i}=b_{k,i}\cdot q_{k,i}\cdot s_{k,i},
    \label{eq:routing-evidence}
\end{equation}
where zero-norm pairs receive $s_{k,i}=0$ and $\gamma\geq0$ is the compatibility threshold. The binary eligibility mask $b_{k,i}$ equals one only when teacher $k$ is both available for molecule $i$ ($m_{k,i}=1$) and sufficiently aligned with the task gradient ($s_{k,i}>\gamma$), and equals zero otherwise. Among the retained teachers, the routing score $e_{k,i}$ combines directional agreement $s_{k,i}$ with the calibrated gradient magnitude $q_{k,i}$. A teacher consequently receives strong evidence only when its guidance is both compatible with the task and substantial enough to affect the update.

\noindent\textbf{Reserve routing mass for abstention.}
After gradient normalization and conflict filtering, FORTE must determine whether the retained teachers provide enough evidence to justify distillation. Normalizing only across the retained teachers would always assign them positive weight, even when all routing scores are weak. FORTE therefore performs a second normalization that includes a null route, which represents using no teacher for the current molecule:
\begin{equation}
    \begin{aligned}
        d_i&=\varepsilon_\omega
        +\sum_{j\in\K}b_{j,i}\cdot\exp(e_{j,i}/\tau),
        &\omega_{0,i}&=\frac{\varepsilon_\omega}{d_i},
        &\omega_{k,i}&=\frac{b_{k,i}\cdot\exp(e_{k,i}/\tau)}{d_i},\\
        r_i&=\sum_{k\in\K}\omega_{k,i}\cdot e_{k,i},
        &\pi_{k,i}&=r_i\cdot\omega_{k,i},
        &\pi_{0,i}&=1-\sum_{k\in\K}\pi_{k,i}
        =(1-r_i)+r_i\cdot\omega_{0,i}.
    \end{aligned}
    \label{eq:route-mass}
\end{equation}
Here, $\omega_{k,i}$ is the initial routing weight of teacher $k$, while $\omega_{0,i}$ is the weight assigned to the null route. The temperature $\tau$ controls how sharply FORTE distinguishes among teachers, and $\varepsilon_\omega>0$ reserves a baseline score for abstention. The aggregate evidence $r_i\in[0,1]$ then determines how much of the initial teacher allocation is retained: strong and consistent evidence yields a larger $r_i$, whereas weak evidence shifts more weight to $\pi_{0,i}$. The final abstention weight $\pi_{0,i}$ therefore combines the uncommitted mass $1-r_i$ with the null-route mass $r_i\cdot\omega_{0,i}$. If no teacher passes the conflict filter, then $\omega_{0,i}=1$, $r_i=0$, and $\pi_{0,i}=1$. In that case, no teacher contributes to the update, allowing the student to learn entirely from the supervised objective and avoid negative transfer.

Having calibrated, filtered, and weighted the teacher gradients, FORTE forms the routed gradient
$\bm{a}_i=\sum_k\pi_{k,i}\cdot\bar{\bm{u}}_{k,i}$.
The final objective and its embedding gradient are
\begin{equation}
    \ell_{\mathrm{FORTE},i}
    =\ell_i^{\mathrm{sup}}
    +\lambda\cdot\sum_k
    \detach(\pi_{k,i}\cdot c_{k,i})\cdot\ell_{k,i}^{\mathrm{kd}},
    \qquad
    \nabla_{\bm{h}_i}\ell_{\mathrm{FORTE},i}
    =\bm{g}_i+\lambda\cdot\bm{a}_i.
    \label{eq:final-update}
\end{equation}
The construction directly yields the local certificate
\begin{equation}
    \bm{g}_i^\top\bm{a}_i
    =r_i^2\cdot\norm{\bm{g}_i}^2,
    \qquad
    \norm{\bm{a}_i}\leq r_i\cdot\norm{\bm{g}_i},
    \qquad
    0\leq r_i\leq1.
    \label{eq:local-certificate}
\end{equation}
Thus, the routed teacher gradient remains aligned with the task gradient and cannot dominate its magnitude. These properties provide the foundation for the convergence analysis in Section~\ref{sec:theory}.

\subsection{Theoretical Guarantees}
\label{sec:theory}

\noindent\textbf{Restricted Isometry Assumption}: FORTE routes teacher supervision using latent-space gradients, whereas training updates the GNN parameters. We connect these spaces through a restricted scaled isometry assumption (Appendix~\ref{sec:batch_isometry}, Definition~\ref{def:batch_rsi}). Here, $\bm a_i$ is the routed auxiliary gradient defined in Eq.~\eqref{eq:final-update}. For a batch $B$ of size $b$, define $\bm g_B=b^{-1/2}(\bm g_i)_{i\in B}$, $\bm a_B=b^{-1/2}(\bm a_i)_{i\in B}$, and $\bm J_B=b^{-1/2}[D_{\bm\theta}\bm h_i]_{i\in B}$. The assumption requires the Jacobian to approximately preserve squared norms, up to a common scale, on the task--auxiliary subspace:
\begin{equation}
 \alpha_B(1-\delta_B)\norm{\bm v}^2
 \le\norm{\bm J_B^\top\bm v}^2
 \le\alpha_B(1+\delta_B)\norm{\bm v}^2,
 \qquad \bm v\in\operatorname{span}\{\bm g_B,\bm a_B\},
 \label{eq:restricted-isometry-short}
\end{equation}
where $\alpha_B>0$ and $0\le\delta_B<1$. Lemma~\ref{lem:batch_transfer_theta} transfers the latent-space certificate to GNN parameter space, ensuring nonnegative auxiliary alignment when $R_B\ge\delta_B$, where $R_B^2=\sum_{i\in B} r_i^2\norm{\bm g_i}^2/\sum_{i\in B}\norm{\bm g_i}^2$, with value zero for a zero denominator. Appendix~\ref{sec:gnn_isometry_cases} establishes sufficient conditions for this assumption in GCN, GIN, and MPNN architectures.

We compare raw uniform weighting from Eq.~\eqref{eq:uniform-objective}, normalized uniform weighting that applies Eq.~\eqref{eq:normalization} before averaging, and FORTE from Eq.~\eqref{eq:final-update}. Let $b_{\mathrm{raw}}$ bound the unnormalized teacher-gradient norm. Let $(\gamma_{\mathrm n},\kappa_{\mathrm n})$ denote the conflict margin and relative gradient norm for normalized uniform weighting, and let $(\mu_{\mathrm f},\rho_{\mathrm f})$ denote the corresponding descent and update-norm factors for FORTE.

\begin{theorem}[Three-way convergence comparison, informal]
Under smoothness and restricted isometry,
\begin{align}
 \text{raw uniform}:&\ O(t^{-1})+O(\lambda^2\cdot b_{\mathrm{raw}}^2),\quad
 \text{normalized uniform}:\ c_{\mathrm n}/t,\quad
 \text{FORTE}:\ c_{\mathrm f}/t,
 \label{eq:three-way-rate}
 \\[-2pt]
 s_{\mathrm{f}\leftarrow\mathrm n}
 &=\frac{c_{\mathrm n}}{c_{\mathrm f}}
 =\left(\frac{\mu_{\mathrm f}}{1-\lambda\cdot\gamma_{\mathrm n}}\right)^2
  \cdot\left(\frac{1+\lambda\cdot\kappa_{\mathrm n}}{\rho_{\mathrm f}}\right)^2,
 \qquad \lambda\cdot\gamma_{\mathrm n}<1.
 \label{eq:short-speedup}
\end{align}
\end{theorem}

Normalization removes the nonvanishing error term of raw uniform weighting by scaling each teacher gradient with the task gradient. Normalized uniform weighting still incurs the conflict penalty $1-\lambda\cdot\gamma_{\mathrm n}$, while FORTE removes conflicting directions. The first factor in Eq.~\eqref{eq:short-speedup} measures the task descent recovered by avoiding negative transfer. The second measures the smaller update norm obtained by routing teachers instead of averaging them uniformly. Therefore, $s_{\mathrm{f}\leftarrow\mathrm n}>1$ gives a smaller sufficient iteration budget for FORTE.

\begin{theorem}[EMA variance reduction, informal]
Under finite teacher-scale variance and Lipschitz routing, the conditional update variances obtained using an EMA over observed teacher embeddings and using the current batch estimate satisfy $\sigma^2_{\mathrm{EMA},t}\le\sigma^2_{\mathrm{inst},t}$, with strict inequality whenever scale noise and routing sensitivity are nonzero.
\end{theorem}

The EMA reduces the variance of stochastic updates, while the current mini-batch cosine similarities determine teacher compatibility. At inference, FORTE discards the teachers, projection heads, EMA states, and router. The student produces task predictions directly from the 2D molecular graph. The classification prediction protocol is detailed in Appendix C.1.

\section{Experiments}
\label{sec:experiments}

\paragraph{Datasets and evaluation protocol.}
In the evaluation stage, we use 8 molecular property prediction datasets from MoleculeNet, including BBBP, BACE, ClinTox, HIV, MUV, SIDER, Tox21, and ToxCast, with ROC-AUC as the evaluation metric. For broader evaluation, we also test the effectiveness of FORTE on 4 regression datasets (ESOL, Lipophilicity, Malaria, and CEP) with root mean square error (RMSE) as the metric. Following the standard protocol, each dataset is divided into training, validation, and test sets with a strict scaffold split at a ratio of 8:1:1; the test set is never used for hyperparameter, checkpoint, or ensemble-coefficient selection. Each model is trained for 100 epochs on both classification and regression datasets. Please see Appendices~\ref{sec:implementation-details}, \ref{sec:competitors}, and~\ref{sec:teacher-details} for implementation and backbone details, comparison protocols, and pre-trained teacher weights, respectively.

\subsection{RQ1: Downstream Effectiveness}
\label{sec:downstream-effectiveness}

\researchquestion{Does FORTE consistently improve molecular property prediction across classification and regression tasks and different student backbones, while improving downstream optimization?}

\paragraph{Classification Results.}
We first evaluate FORTE on 8 molecular property prediction datasets with 3 student backbones (GIN, MolCLR, and Mole-BERT), and Table~\ref{tab:classification-rocauc} reports the main results. We observe that the student backbones equipped with FORTE achieve state-of-the-art performance. The average margins over the strongest comparator are 5.2 percentage points for GIN (D\&D), 6.1 for MolCLR (IEM), and 3.5 for Mole-BERT (D\&D). The gains hold across all 3 pre-trained graph backbones, showing that teacher supervision remains useful even when the student already benefits from graph pre-training. We further evaluate FORTE on a wider range of drug-discovery tasks, including 4 regression benchmarks. Please see Appendix~\ref{sec:regression-results} for the corresponding comparison results.

\begin{table}[!htbp]
\centering
\caption{ROC-AUC (\%) performance of different methods on eight molecular property classification datasets under scaffold splitting; reproduced results are reported as mean $\pm$ standard deviation over three random seeds (0--2), where available. Best and second-best results, ranked before rounding, within each backbone block are bold and underlined, respectively.}
\label{tab:classification-rocauc}
\definecolor{stdtext}{HTML}{4A5562}
\definecolor{gaintext}{HTML}{666666}
\newcommand{\mscore}[2]{#1\raisebox{-.2ex}{\textcolor{stdtext}{\scriptsize\,$\pm$#2}}}
\newcommand{\mgain}[1]{\hspace{1.2em}\makebox[2em][r]{\textcolor{gaintext}{\tiny #1}}}
\small
\setlength{\tabcolsep}{3.5pt}
\setlength{\aboverulesep}{1pt}
\setlength{\belowrulesep}{1pt}
\renewcommand{\arraystretch}{1.19}
\resizebox{\linewidth}{!}{%
\begin{tabular}{@{}c|c|ccccccccc@{}}
\toprule
\textbf{Type} & \textbf{Method} & \textbf{Tox21} & \textbf{ToxCast} & \textbf{SIDER} & \textbf{ClinTox} & \textbf{MUV} & \textbf{HIV} & \textbf{BBBP} & \textbf{BACE} & \textbf{Average} \\
\midrule
Student & \textbf{GIN} & \cellcolor[rgb]{0.828,0.907,0.775}\mscore{76.4}{0.3} & \cellcolor[rgb]{0.841,0.913,0.790}\mscore{63.8}{0.2} & \cellcolor[rgb]{0.847,0.917,0.798}\mscore{60.5}{0.4} & \cellcolor[rgb]{0.870,0.929,0.829}\mscore{66.3}{1.6} & \cellcolor[rgb]{0.831,0.908,0.778}\mscore{74.2}{0.7} & \cellcolor[rgb]{0.804,0.893,0.742}\mscore{77.5}{0.8} & \cellcolor[rgb]{0.866,0.928,0.824}\mscore{66.2}{3.9} & \cellcolor[rgb]{0.802,0.892,0.740}\mscore{79.9}{1.5} & \cellcolor[rgb]{0.838,0.912,0.787}70.6 \\
\cline{1-2}
\multirow{2}{*}{Fusion} & +Uniform-Fused & \cellcolor[rgb]{0.833,0.909,0.782}\mscore{76.1}{0.2} & \cellcolor[rgb]{0.849,0.917,0.802}\mscore{63.3}{0.2} & \cellcolor[rgb]{0.857,0.922,0.811}\mscore{59.7}{0.3} & \cellcolor[rgb]{0.889,0.939,0.854}\mscore{62.4}{2.0} & \cellcolor[rgb]{0.818,0.901,0.761}\mscore{75.8}{2.2} & \cellcolor[rgb]{0.806,0.895,0.745}\mscore{77.3}{1.7} & \cellcolor[rgb]{0.882,0.936,0.845}\mscore{65.0}{1.0} & \cellcolor[rgb]{0.805,0.893,0.743}\mscore{79.7}{1.2} & \cellcolor[rgb]{0.846,0.916,0.798}69.9 \\
 & +MoE-Fused & \cellcolor[rgb]{0.821,0.902,0.766}\mscore{\underline{76.8}}{1.0} & \cellcolor[rgb]{0.837,0.911,0.786}\mscore{64.0}{1.3} & \cellcolor[rgb]{0.847,0.917,0.798}\mscore{60.5}{0.3} & \cellcolor[rgb]{0.885,0.938,0.849}\mscore{63.2}{0.7} & \cellcolor[rgb]{0.803,0.892,0.741}\mscore{77.7}{1.9} & \cellcolor[rgb]{0.793,0.887,0.728}\mscore{\underline{78.2}}{1.7} & \cellcolor[rgb]{0.842,0.914,0.793}\mscore{68.0}{2.5} & \cellcolor[rgb]{0.800,0.891,0.738}\mscore{80.1}{0.8} & \cellcolor[rgb]{0.833,0.909,0.782}71.1 \\
\cline{1-2}
\multirow{3}{*}{\shortstack{Loss\\weighting}} & +Uniform-KD & \cellcolor[rgb]{0.825,0.905,0.770}\mscore{76.6}{0.4} & \cellcolor[rgb]{0.846,0.916,0.797}\mscore{63.5}{0.5} & \cellcolor[rgb]{0.854,0.920,0.808}\mscore{59.9}{1.0} & \cellcolor[rgb]{0.886,0.938,0.850}\mscore{62.9}{3.0} & \cellcolor[rgb]{0.800,0.891,0.738}\mscore{78.0}{0.7} & \cellcolor[rgb]{0.799,0.891,0.736}\mscore{77.8}{0.2} & \cellcolor[rgb]{0.847,0.917,0.800}\mscore{67.6}{3.8} & \cellcolor[rgb]{0.803,0.893,0.741}\mscore{79.8}{1.4} & \cellcolor[rgb]{0.836,0.911,0.785}70.8 \\
 & +Learned-Gate & \cellcolor[rgb]{0.842,0.914,0.793}\mscore{75.6}{0.2} & \cellcolor[rgb]{0.842,0.914,0.793}\mscore{63.7}{0.3} & \cellcolor[rgb]{0.849,0.917,0.802}\mscore{60.3}{0.6} & \cellcolor[rgb]{0.886,0.938,0.850}\mscore{62.9}{4.7} & \cellcolor[rgb]{0.806,0.894,0.745}\mscore{77.3}{1.4} & \cellcolor[rgb]{0.802,0.892,0.740}\mscore{77.6}{1.3} & \cellcolor[rgb]{0.853,0.920,0.807}\mscore{67.2}{3.2} & \cellcolor[rgb]{0.816,0.900,0.759}\mscore{78.5}{0.1} & \cellcolor[rgb]{0.841,0.913,0.791}70.4 \\
 & +Confidence-Gate & \cellcolor[rgb]{0.825,0.905,0.770}\mscore{76.6}{0.6} & \cellcolor[rgb]{0.844,0.915,0.795}\mscore{63.6}{0.2} & \cellcolor[rgb]{0.842,0.913,0.792}\mscore{\underline{60.9}}{0.7} & \cellcolor[rgb]{0.894,0.942,0.861}\mscore{61.4}{1.1} & \cellcolor[rgb]{0.815,0.900,0.758}\mscore{76.1}{2.5} & \cellcolor[rgb]{0.805,0.894,0.744}\mscore{77.4}{1.4} & \cellcolor[rgb]{0.869,0.928,0.828}\mscore{66.0}{1.7} & \cellcolor[rgb]{0.802,0.892,0.740}\mscore{79.9}{0.8} & \cellcolor[rgb]{0.842,0.914,0.793}70.2 \\
\cline{1-2}
\multirow{3}{*}{\shortstack{Gradient\\optimization}} & +GradNorm & \cellcolor[rgb]{0.830,0.907,0.777}\mscore{76.3}{0.5} & \cellcolor[rgb]{0.854,0.920,0.808}\mscore{63.0}{0.3} & \cellcolor[rgb]{0.852,0.920,0.806}\mscore{60.0}{1.0} & \cellcolor[rgb]{0.879,0.934,0.842}\mscore{64.3}{2.3} & \cellcolor[rgb]{0.827,0.906,0.774}\mscore{74.6}{1.0} & \cellcolor[rgb]{0.823,0.904,0.768}\mscore{76.2}{0.8} & \cellcolor[rgb]{0.874,0.932,0.835}\mscore{65.6}{2.7} & \cellcolor[rgb]{0.810,0.896,0.751}\mscore{79.1}{1.4} & \cellcolor[rgb]{0.846,0.916,0.798}69.9 \\
 & +PCGrad & \cellcolor[rgb]{0.825,0.905,0.770}\mscore{76.6}{0.6} & \cellcolor[rgb]{0.852,0.919,0.806}\mscore{63.1}{0.6} & \cellcolor[rgb]{0.847,0.917,0.800}\mscore{60.4}{0.1} & \cellcolor[rgb]{0.894,0.942,0.861}\mscore{61.3}{7.0} & \cellcolor[rgb]{0.823,0.903,0.767}\mscore{75.2}{0.6} & \cellcolor[rgb]{0.810,0.896,0.750}\mscore{77.1}{0.5} & \cellcolor[rgb]{0.860,0.923,0.816}\mscore{66.7}{2.4} & \cellcolor[rgb]{0.797,0.890,0.734}\mscore{80.4}{0.9} & \cellcolor[rgb]{0.843,0.915,0.794}70.1 \\
 & +CAGrad & \cellcolor[rgb]{0.839,0.912,0.788}\mscore{75.8}{0.8} & \cellcolor[rgb]{0.837,0.911,0.786}\mscore{64.0}{0.6} & \cellcolor[rgb]{0.844,0.915,0.795}\mscore{60.7}{0.7} & \cellcolor[rgb]{0.869,0.928,0.829}\mscore{\underline{66.5}}{4.8} & \cellcolor[rgb]{0.858,0.923,0.814}\mscore{70.8}{1.9} & \cellcolor[rgb]{0.799,0.891,0.736}\mscore{77.8}{1.5} & \cellcolor[rgb]{0.806,0.895,0.746}\mscore{\underline{70.7}}{1.9} & \cellcolor[rgb]{0.808,0.896,0.748}\mscore{79.3}{0.3} & \cellcolor[rgb]{0.837,0.912,0.787}70.7 \\
\cline{1-2}
\multirow{4}{*}{\shortstack{Molecular\\distillation}} & +CCMD & \cellcolor[rgb]{0.964,0.980,0.953}\mscore{68.6}{0.2} & \cellcolor[rgb]{0.964,0.980,0.953}\mscore{56.5}{0.3} & \cellcolor[rgb]{0.964,0.980,0.953}\mscore{51.1}{0.9} & \cellcolor[rgb]{0.964,0.980,0.953}\mscore{46.5}{6.5} & \cellcolor[rgb]{0.964,0.980,0.953}\mscore{57.7}{9.0} & \cellcolor[rgb]{0.964,0.980,0.953}\mscore{66.9}{1.9} & \cellcolor[rgb]{0.964,0.980,0.953}\mscore{58.8}{0.8} & \cellcolor[rgb]{0.964,0.980,0.953}\mscore{63.5}{7.6} & \cellcolor[rgb]{0.964,0.980,0.953}58.7 \\
 & +MolKD & \cellcolor[rgb]{0.896,0.944,0.863}\mscore{72.5}{0.7} & \cellcolor[rgb]{0.877,0.933,0.838}\mscore{61.7}{0.5} & \cellcolor[rgb]{0.863,0.926,0.821}\mscore{59.1}{0.8} & \cellcolor[rgb]{0.893,0.942,0.860}\mscore{61.5}{3.7} & \cellcolor[rgb]{0.803,0.892,0.741}\mscore{77.7}{1.2} & \cellcolor[rgb]{0.827,0.906,0.773}\mscore{75.9}{2.0} & \cellcolor[rgb]{0.890,0.940,0.856}\mscore{64.4}{3.9} & \cellcolor[rgb]{0.776,0.878,0.706}\mscore{\textbf{82.6}}{3.6} & \cellcolor[rgb]{0.851,0.918,0.804}69.4 \\
 & +IEM & \cellcolor[rgb]{0.862,0.924,0.818}\mscore{74.5}{0.4} & \cellcolor[rgb]{0.863,0.925,0.819}\mscore{62.5}{0.8} & \cellcolor[rgb]{0.863,0.926,0.821}\mscore{59.1}{1.7} & \cellcolor[rgb]{0.888,0.938,0.853}\mscore{62.6}{4.1} & \cellcolor[rgb]{0.803,0.892,0.741}\mscore{77.7}{2.9} & \cellcolor[rgb]{0.797,0.890,0.734}\mscore{77.9}{1.3} & \cellcolor[rgb]{0.825,0.905,0.771}\mscore{69.3}{1.9} & \cellcolor[rgb]{0.824,0.904,0.769}\mscore{77.7}{3.5} & \cellcolor[rgb]{0.843,0.914,0.794}70.2 \\
 & +D\&D & \cellcolor[rgb]{0.829,0.907,0.776}\mscore{76.3}{0.2} & \cellcolor[rgb]{0.830,0.907,0.777}\mscore{\underline{64.4}}{0.1} & \cellcolor[rgb]{0.852,0.919,0.806}\mscore{60.0}{0.2} & \cellcolor[rgb]{0.873,0.931,0.834}\mscore{65.6}{1.6} & \cellcolor[rgb]{0.776,0.878,0.706}\mscore{\textbf{81.0}}{1.1} & \cellcolor[rgb]{0.805,0.893,0.743}\mscore{77.4}{1.2} & \cellcolor[rgb]{0.888,0.938,0.852}\mscore{64.6}{2.9} & \cellcolor[rgb]{0.794,0.888,0.730}\mscore{80.7}{2.0} & \cellcolor[rgb]{0.831,0.908,0.778}\underline{71.3} \\
\cline{1-2}
Ours & \textbf{FORTE} & \cellcolor[rgb]{0.776,0.878,0.706}\mscore{\textbf{79.4}}{0.5} & \cellcolor[rgb]{0.776,0.878,0.706}\mscore{\textbf{67.6}}{0.2} & \cellcolor[rgb]{0.776,0.878,0.706}\mscore{\textbf{66.1}}{0.4} & \cellcolor[rgb]{0.776,0.878,0.706}\mscore{\textbf{86.1}}{3.3} & \cellcolor[rgb]{0.794,0.888,0.730}\mscore{\underline{78.7}}{1.0} & \cellcolor[rgb]{0.776,0.878,0.706}\mscore{\textbf{79.3}}{3.1} & \cellcolor[rgb]{0.776,0.878,0.706}\mscore{\textbf{73.0}}{5.6} & \cellcolor[rgb]{0.785,0.883,0.719}\mscore{\underline{81.6}}{1.2} & \cellcolor[rgb]{0.776,0.878,0.706}\textbf{76.5} \\
\hline
Student & \textbf{MolCLR} & \cellcolor[rgb]{0.980,0.849,0.769}\mscore{\underline{75.2}}{0.4} & \cellcolor[rgb]{0.981,0.856,0.778}\mscore{63.7}{0.5} & \cellcolor[rgb]{0.983,0.874,0.806}\mscore{60.5}{1.5} & \cellcolor[rgb]{0.989,0.919,0.875}\mscore{64.6}{11.0} & \cellcolor[rgb]{0.982,0.871,0.801}\mscore{68.3}{0.9} & \cellcolor[rgb]{0.984,0.884,0.823}\mscore{74.0}{2.9} & \cellcolor[rgb]{0.982,0.868,0.796}\mscore{64.5}{4.8} & \cellcolor[rgb]{0.987,0.907,0.857}\mscore{74.8}{1.6} & \cellcolor[rgb]{0.984,0.879,0.815}68.2 \\
\cline{1-2}
\multirow{2}{*}{Fusion} & +Uniform-Fused & \cellcolor[rgb]{0.981,0.854,0.776}\mscore{74.7}{0.2} & \cellcolor[rgb]{0.982,0.861,0.786}\mscore{63.2}{1.0} & \cellcolor[rgb]{0.982,0.862,0.788}\mscore{61.7}{1.7} & \cellcolor[rgb]{0.990,0.923,0.881}\mscore{63.8}{3.9} & \cellcolor[rgb]{0.978,0.836,0.748}\mscore{74.2}{2.3} & \cellcolor[rgb]{0.978,0.837,0.750}\mscore{77.0}{0.4} & \cellcolor[rgb]{0.980,0.851,0.771}\mscore{66.8}{4.0} & \cellcolor[rgb]{0.985,0.890,0.832}\mscore{75.7}{4.2} & \cellcolor[rgb]{0.982,0.867,0.795}69.6 \\
 & +MoE-Fused & \cellcolor[rgb]{0.980,0.852,0.771}\mscore{75.0}{0.3} & \cellcolor[rgb]{0.982,0.861,0.786}\mscore{63.2}{0.7} & \cellcolor[rgb]{0.982,0.873,0.805}\mscore{60.6}{0.9} & \cellcolor[rgb]{0.994,0.958,0.935}\mscore{57.4}{2.7} & \cellcolor[rgb]{0.977,0.833,0.744}\mscore{74.7}{2.3} & \cellcolor[rgb]{0.983,0.874,0.806}\mscore{74.7}{2.0} & \cellcolor[rgb]{0.978,0.839,0.752}\mscore{68.5}{2.6} & \cellcolor[rgb]{0.996,0.969,0.953}\mscore{71.4}{4.6} & \cellcolor[rgb]{0.984,0.880,0.816}68.2 \\
\cline{1-2}
\multirow{3}{*}{\shortstack{Loss\\weighting}} & +Uniform-KD & \cellcolor[rgb]{0.981,0.854,0.776}\mscore{74.7}{0.2} & \cellcolor[rgb]{0.981,0.860,0.785}\mscore{63.3}{0.8} & \cellcolor[rgb]{0.982,0.871,0.802}\mscore{60.8}{1.2} & \cellcolor[rgb]{0.992,0.939,0.907}\mscore{60.8}{7.2} & \cellcolor[rgb]{0.978,0.837,0.750}\mscore{74.0}{0.4} & \cellcolor[rgb]{0.982,0.872,0.803}\mscore{74.8}{2.1} & \cellcolor[rgb]{0.979,0.843,0.759}\mscore{67.9}{3.5} & \cellcolor[rgb]{0.985,0.889,0.829}\mscore{75.8}{2.3} & \cellcolor[rgb]{0.982,0.873,0.804}69.0 \\
 & +Learned-Gate & \cellcolor[rgb]{0.981,0.858,0.783}\mscore{74.3}{0.1} & \cellcolor[rgb]{0.982,0.868,0.798}\mscore{62.5}{0.5} & \cellcolor[rgb]{0.981,0.858,0.782}\mscore{\underline{62.1}}{1.6} & \cellcolor[rgb]{0.992,0.938,0.905}\mscore{61.0}{3.1} & \cellcolor[rgb]{0.980,0.849,0.769}\mscore{71.9}{2.8} & \cellcolor[rgb]{0.976,0.817,0.720}\mscore{\underline{78.2}}{0.3} & \cellcolor[rgb]{0.978,0.840,0.755}\mscore{68.3}{3.3} & \cellcolor[rgb]{0.984,0.883,0.820}\mscore{76.1}{1.2} & \cellcolor[rgb]{0.982,0.869,0.800}69.3 \\
 & +Confidence-Gate & \cellcolor[rgb]{0.981,0.854,0.776}\mscore{74.7}{0.5} & \cellcolor[rgb]{0.980,0.853,0.775}\mscore{63.9}{0.9} & \cellcolor[rgb]{0.983,0.875,0.807}\mscore{60.4}{1.6} & \cellcolor[rgb]{0.992,0.939,0.907}\mscore{60.8}{5.8} & \cellcolor[rgb]{0.977,0.826,0.733}\mscore{75.9}{0.9} & \cellcolor[rgb]{0.983,0.874,0.806}\mscore{74.7}{0.1} & \cellcolor[rgb]{0.980,0.849,0.769}\mscore{67.0}{5.5} & \cellcolor[rgb]{0.995,0.966,0.947}\mscore{71.6}{8.5} & \cellcolor[rgb]{0.983,0.876,0.809}68.6 \\
\cline{1-2}
\multirow{3}{*}{\shortstack{Gradient\\optimization}} & +GradNorm & \cellcolor[rgb]{0.980,0.852,0.771}\mscore{75.0}{0.2} & \cellcolor[rgb]{0.982,0.865,0.793}\mscore{62.8}{0.1} & \cellcolor[rgb]{0.985,0.887,0.826}\mscore{59.2}{1.4} & \cellcolor[rgb]{0.991,0.935,0.899}\mscore{61.7}{3.0} & \cellcolor[rgb]{0.984,0.884,0.823}\mscore{65.9}{0.6} & \cellcolor[rgb]{0.978,0.842,0.756}\mscore{76.7}{1.4} & \cellcolor[rgb]{0.977,0.831,0.740}\mscore{\underline{69.6}}{2.3} & \cellcolor[rgb]{0.990,0.927,0.888}\mscore{73.7}{7.6} & \cellcolor[rgb]{0.984,0.881,0.817}68.1 \\
 & +PCGrad & \cellcolor[rgb]{0.981,0.856,0.778}\mscore{74.6}{1.2} & \cellcolor[rgb]{0.981,0.858,0.781}\mscore{63.5}{0.5} & \cellcolor[rgb]{0.982,0.866,0.794}\mscore{61.3}{0.4} & \cellcolor[rgb]{0.990,0.925,0.884}\mscore{63.5}{2.8} & \cellcolor[rgb]{0.983,0.878,0.812}\mscore{67.1}{0.5} & \cellcolor[rgb]{0.980,0.853,0.774}\mscore{76.0}{0.9} & \cellcolor[rgb]{0.982,0.866,0.794}\mscore{64.7}{4.3} & \cellcolor[rgb]{0.982,0.863,0.790}\mscore{77.2}{3.6} & \cellcolor[rgb]{0.983,0.877,0.812}68.5 \\
 & +CAGrad & \cellcolor[rgb]{0.981,0.856,0.778}\mscore{74.6}{0.6} & \cellcolor[rgb]{0.982,0.868,0.798}\mscore{62.5}{0.2} & \cellcolor[rgb]{0.982,0.863,0.790}\mscore{61.6}{0.2} & \cellcolor[rgb]{0.990,0.926,0.886}\mscore{63.2}{3.9} & \cellcolor[rgb]{0.984,0.884,0.823}\mscore{65.9}{0.7} & \cellcolor[rgb]{0.976,0.819,0.722}\mscore{78.1}{0.7} & \cellcolor[rgb]{0.979,0.844,0.761}\mscore{67.7}{2.8} & \cellcolor[rgb]{0.980,0.852,0.772}\mscore{\underline{77.8}}{0.2} & \cellcolor[rgb]{0.982,0.873,0.805}68.9 \\
\cline{1-2}
\multirow{4}{*}{\shortstack{Molecular\\distillation}} & +CCMD & \cellcolor[rgb]{0.996,0.969,0.953}\mscore{63.6}{9.8} & \cellcolor[rgb]{0.996,0.969,0.953}\mscore{53.2}{0.7} & \cellcolor[rgb]{0.996,0.969,0.953}\mscore{50.8}{2.5} & \cellcolor[rgb]{0.996,0.969,0.953}\mscore{55.4}{4.9} & \cellcolor[rgb]{0.996,0.969,0.953}\mscore{51.5}{3.5} & \cellcolor[rgb]{0.996,0.969,0.953}\mscore{68.7}{3.2} & \cellcolor[rgb]{0.996,0.969,0.953}\mscore{50.2}{5.5} & \cellcolor[rgb]{0.989,0.920,0.876}\mscore{74.1}{1.1} & \cellcolor[rgb]{0.996,0.969,0.953}58.4 \\
 & +MolKD & \cellcolor[rgb]{0.982,0.873,0.804}\mscore{72.9}{0.1} & \cellcolor[rgb]{0.983,0.874,0.805}\mscore{62.1}{0.6} & \cellcolor[rgb]{0.987,0.909,0.860}\mscore{56.9}{1.6} & \cellcolor[rgb]{0.987,0.907,0.857}\mscore{\underline{66.7}}{7.2} & \cellcolor[rgb]{0.976,0.821,0.725}\mscore{76.7}{0.8} & \cellcolor[rgb]{0.982,0.868,0.797}\mscore{75.1}{0.7} & \cellcolor[rgb]{0.979,0.842,0.759}\mscore{67.9}{0.8} & \cellcolor[rgb]{0.986,0.893,0.835}\mscore{75.6}{5.3} & \cellcolor[rgb]{0.982,0.870,0.801}69.2 \\
 & +IEM & \cellcolor[rgb]{0.980,0.850,0.771}\mscore{75.1}{0.7} & \cellcolor[rgb]{0.980,0.851,0.771}\mscore{64.2}{0.3} & \cellcolor[rgb]{0.982,0.868,0.797}\mscore{61.1}{0.3} & \cellcolor[rgb]{0.988,0.910,0.863}\mscore{66.1}{7.3} & \cellcolor[rgb]{0.977,0.835,0.746}\mscore{74.4}{2.6} & \cellcolor[rgb]{0.984,0.884,0.822}\mscore{74.0}{0.6} & \cellcolor[rgb]{0.977,0.835,0.746}\mscore{69.0}{1.7} & \cellcolor[rgb]{0.987,0.899,0.844}\mscore{75.3}{2.1} & \cellcolor[rgb]{0.982,0.864,0.792}\underline{69.9} \\
 & +D\&D & \cellcolor[rgb]{0.980,0.849,0.769}\mscore{\underline{75.2}}{0.6} & \cellcolor[rgb]{0.979,0.848,0.766}\mscore{\underline{64.4}}{0.1} & \cellcolor[rgb]{0.982,0.872,0.803}\mscore{60.7}{0.2} & \cellcolor[rgb]{0.990,0.927,0.888}\mscore{63.0}{6.0} & \cellcolor[rgb]{0.974,0.808,0.705}\mscore{\textbf{79.0}}{1.4} & \cellcolor[rgb]{0.979,0.847,0.764}\mscore{76.4}{1.4} & \cellcolor[rgb]{0.981,0.855,0.776}\mscore{66.3}{3.4} & \cellcolor[rgb]{0.991,0.931,0.894}\mscore{73.5}{3.1} & \cellcolor[rgb]{0.982,0.865,0.792}69.8 \\
\cline{1-2}
Ours & \textbf{FORTE} & \cellcolor[rgb]{0.974,0.808,0.705}\mscore{\textbf{79.2}}{0.6} & \cellcolor[rgb]{0.974,0.808,0.705}\mscore{\textbf{68.1}}{0.3} & \cellcolor[rgb]{0.974,0.808,0.705}\mscore{\textbf{67.2}}{1.0} & \cellcolor[rgb]{0.974,0.808,0.705}\mscore{\textbf{84.7}}{3.5} & \cellcolor[rgb]{0.976,0.819,0.722}\mscore{\underline{77.1}}{2.1} & \cellcolor[rgb]{0.974,0.808,0.705}\mscore{\textbf{78.8}}{0.3} & \cellcolor[rgb]{0.974,0.808,0.705}\mscore{\textbf{72.8}}{3.9} & \cellcolor[rgb]{0.974,0.808,0.705}\mscore{\textbf{80.2}}{5.2} & \cellcolor[rgb]{0.974,0.808,0.705}\textbf{76.0} \\
\hline
Student & \textbf{Mole-BERT} & \cellcolor[rgb]{0.754,0.851,0.936}\mscore{77.5}{0.8} & \cellcolor[rgb]{0.787,0.872,0.945}\mscore{65.5}{0.1} & \cellcolor[rgb]{0.804,0.882,0.949}\mscore{63.9}{1.1} & \cellcolor[rgb]{0.817,0.889,0.952}\mscore{73.6}{3.0} & \cellcolor[rgb]{0.761,0.855,0.938}\mscore{78.3}{2.1} & \cellcolor[rgb]{0.786,0.871,0.945}\mscore{77.2}{1.1} & \cellcolor[rgb]{0.906,0.943,0.976}\mscore{66.5}{0.9} & \cellcolor[rgb]{0.787,0.871,0.945}\mscore{81.9}{0.8} & \cellcolor[rgb]{0.799,0.878,0.948}73.1 \\
\cline{1-2}
\multirow{2}{*}{Fusion} & +Uniform-Fused & \cellcolor[rgb]{0.769,0.860,0.940}\mscore{76.9}{0.5} & \cellcolor[rgb]{0.795,0.876,0.947}\mscore{65.1}{0.7} & \cellcolor[rgb]{0.801,0.879,0.948}\mscore{64.1}{0.5} & \cellcolor[rgb]{0.817,0.889,0.953}\mscore{73.5}{2.8} & \cellcolor[rgb]{0.780,0.867,0.943}\mscore{76.8}{1.6} & \cellcolor[rgb]{0.783,0.868,0.944}\mscore{77.4}{1.2} & \cellcolor[rgb]{0.882,0.929,0.969}\mscore{67.4}{1.1} & \cellcolor[rgb]{0.780,0.867,0.943}\mscore{82.4}{1.2} & \cellcolor[rgb]{0.800,0.878,0.948}73.0 \\
 & +MoE-Fused & \cellcolor[rgb]{0.775,0.864,0.942}\mscore{76.6}{0.4} & \cellcolor[rgb]{0.786,0.870,0.945}\mscore{\underline{65.6}}{0.6} & \cellcolor[rgb]{0.812,0.886,0.951}\mscore{63.5}{1.4} & \cellcolor[rgb]{0.817,0.889,0.952}\mscore{73.6}{2.6} & \cellcolor[rgb]{0.742,0.844,0.933}\mscore{\underline{79.8}}{1.3} & \cellcolor[rgb]{0.785,0.869,0.944}\mscore{77.3}{0.1} & \cellcolor[rgb]{0.880,0.927,0.969}\mscore{67.5}{1.2} & \cellcolor[rgb]{0.780,0.867,0.943}\mscore{82.4}{1.2} & \cellcolor[rgb]{0.796,0.876,0.947}73.3 \\
\cline{1-2}
\multirow{3}{*}{\shortstack{Loss\\weighting}} & +Uniform-KD & \cellcolor[rgb]{0.770,0.861,0.941}\mscore{76.8}{0.4} & \cellcolor[rgb]{0.796,0.877,0.947}\mscore{65.0}{0.4} & \cellcolor[rgb]{0.780,0.867,0.943}\mscore{65.1}{1.5} & \cellcolor[rgb]{0.814,0.888,0.952}\mscore{74.0}{2.7} & \cellcolor[rgb]{0.779,0.866,0.943}\mscore{76.9}{2.6} & \cellcolor[rgb]{0.778,0.866,0.943}\mscore{77.7}{0.6} & \cellcolor[rgb]{0.882,0.929,0.969}\mscore{67.4}{1.0} & \cellcolor[rgb]{0.783,0.868,0.944}\mscore{82.2}{0.9} & \cellcolor[rgb]{0.797,0.877,0.947}73.1 \\
 & +Learned-Gate & \cellcolor[rgb]{0.778,0.865,0.942}\mscore{76.5}{0.8} & \cellcolor[rgb]{0.812,0.886,0.951}\mscore{64.2}{0.3} & \cellcolor[rgb]{0.807,0.882,0.950}\mscore{63.8}{1.3} & \cellcolor[rgb]{0.833,0.899,0.957}\mscore{70.8}{4.3} & \cellcolor[rgb]{0.828,0.896,0.956}\mscore{72.9}{2.5} & \cellcolor[rgb]{0.772,0.861,0.941}\mscore{78.1}{0.7} & \cellcolor[rgb]{0.880,0.927,0.969}\mscore{67.5}{1.2} & \cellcolor[rgb]{0.778,0.866,0.942}\mscore{\underline{82.5}}{0.9} & \cellcolor[rgb]{0.813,0.887,0.951}72.0 \\
 & +Confidence-Gate & \cellcolor[rgb]{0.770,0.861,0.941}\mscore{76.8}{0.6} & \cellcolor[rgb]{0.793,0.875,0.946}\mscore{65.2}{0.6} & \cellcolor[rgb]{0.779,0.866,0.943}\mscore{\underline{65.2}}{1.5} & \cellcolor[rgb]{0.816,0.888,0.952}\mscore{73.8}{3.7} & \cellcolor[rgb]{0.749,0.848,0.936}\mscore{79.2}{1.8} & \cellcolor[rgb]{0.781,0.867,0.943}\mscore{77.5}{1.7} & \cellcolor[rgb]{0.874,0.924,0.967}\mscore{67.7}{1.3} & \cellcolor[rgb]{0.783,0.868,0.944}\mscore{82.2}{0.7} & \cellcolor[rgb]{0.793,0.875,0.946}73.4 \\
\cline{1-2}
\multirow{3}{*}{\shortstack{Gradient\\optimization}} & +GradNorm & \cellcolor[rgb]{0.769,0.860,0.940}\mscore{76.9}{0.6} & \cellcolor[rgb]{0.808,0.883,0.951}\mscore{64.4}{0.2} & \cellcolor[rgb]{0.785,0.869,0.944}\mscore{64.9}{1.5} & \cellcolor[rgb]{0.819,0.890,0.953}\mscore{73.2}{2.2} & \cellcolor[rgb]{0.872,0.923,0.967}\mscore{69.4}{2.7} & \cellcolor[rgb]{0.786,0.871,0.945}\mscore{77.2}{0.8} & \cellcolor[rgb]{0.882,0.929,0.969}\mscore{67.4}{1.0} & \cellcolor[rgb]{0.787,0.871,0.945}\mscore{81.9}{0.3} & \cellcolor[rgb]{0.815,0.888,0.952}71.9 \\
 & +PCGrad & \cellcolor[rgb]{0.770,0.861,0.941}\mscore{76.8}{0.6} & \cellcolor[rgb]{0.802,0.880,0.949}\mscore{64.7}{0.3} & \cellcolor[rgb]{0.814,0.888,0.951}\mscore{63.4}{1.4} & \cellcolor[rgb]{0.824,0.893,0.955}\mscore{72.4}{4.4} & \cellcolor[rgb]{0.876,0.924,0.968}\mscore{69.1}{0.3} & \cellcolor[rgb]{0.775,0.864,0.942}\mscore{77.9}{0.6} & \cellcolor[rgb]{0.882,0.929,0.969}\mscore{67.4}{1.3} & \cellcolor[rgb]{0.789,0.872,0.946}\mscore{81.8}{0.3} & \cellcolor[rgb]{0.818,0.889,0.953}71.7 \\
 & +CAGrad & \cellcolor[rgb]{0.785,0.869,0.944}\mscore{76.2}{0.5} & \cellcolor[rgb]{0.810,0.885,0.951}\mscore{64.3}{0.4} & \cellcolor[rgb]{0.796,0.877,0.947}\mscore{64.3}{0.7} & \cellcolor[rgb]{0.854,0.911,0.962}\mscore{67.3}{3.5} & \cellcolor[rgb]{0.877,0.925,0.968}\mscore{69.0}{2.4} & \cellcolor[rgb]{0.769,0.860,0.941}\mscore{\underline{78.3}}{0.7} & \cellcolor[rgb]{0.880,0.927,0.969}\mscore{67.5}{1.1} & \cellcolor[rgb]{0.786,0.870,0.945}\mscore{82.0}{0.6} & \cellcolor[rgb]{0.827,0.895,0.955}71.1 \\
\cline{1-2}
\multirow{4}{*}{\shortstack{Molecular\\distillation}} & +CCMD & \cellcolor[rgb]{0.959,0.975,0.989}\mscore{68.6}{0.5} & \cellcolor[rgb]{0.959,0.975,0.989}\mscore{56.3}{0.1} & \cellcolor[rgb]{0.959,0.975,0.989}\mscore{56.1}{0.8} & \cellcolor[rgb]{0.959,0.975,0.989}\mscore{49.3}{9.6} & \cellcolor[rgb]{0.959,0.975,0.989}\mscore{62.5}{0.7} & \cellcolor[rgb]{0.959,0.975,0.989}\mscore{66.1}{0.6} & \cellcolor[rgb]{0.959,0.975,0.989}\mscore{64.5}{2.2} & \cellcolor[rgb]{0.959,0.975,0.989}\mscore{70.8}{1.7} & \cellcolor[rgb]{0.959,0.975,0.989}61.8 \\
 & +MolKD & \cellcolor[rgb]{0.801,0.879,0.948}\mscore{75.5}{0.5} & \cellcolor[rgb]{0.831,0.898,0.957}\mscore{63.2}{0.0} & \cellcolor[rgb]{0.815,0.888,0.952}\mscore{63.4}{0.9} & \cellcolor[rgb]{0.812,0.886,0.951}\mscore{74.5}{4.0} & \cellcolor[rgb]{0.780,0.867,0.943}\mscore{76.7}{2.0} & \cellcolor[rgb]{0.783,0.868,0.944}\mscore{77.4}{1.9} & \cellcolor[rgb]{0.901,0.940,0.974}\mscore{66.7}{1.8} & \cellcolor[rgb]{0.804,0.881,0.949}\mscore{80.8}{0.9} & \cellcolor[rgb]{0.810,0.885,0.951}72.3 \\
 & +IEM & \cellcolor[rgb]{0.759,0.854,0.938}\mscore{77.3}{0.1} & \cellcolor[rgb]{0.786,0.871,0.945}\mscore{65.6}{0.5} & \cellcolor[rgb]{0.810,0.885,0.951}\mscore{63.6}{0.5} & \cellcolor[rgb]{0.818,0.890,0.953}\mscore{73.4}{3.6} & \cellcolor[rgb]{0.753,0.851,0.936}\mscore{79.0}{1.2} & \cellcolor[rgb]{0.798,0.877,0.948}\mscore{76.4}{1.3} & \cellcolor[rgb]{0.875,0.924,0.967}\mscore{67.7}{1.3} & \cellcolor[rgb]{0.793,0.875,0.946}\mscore{81.5}{0.7} & \cellcolor[rgb]{0.799,0.878,0.948}73.1 \\
 & +D\&D & \cellcolor[rgb]{0.750,0.849,0.936}\mscore{\underline{77.7}}{0.2} & \cellcolor[rgb]{0.796,0.876,0.947}\mscore{65.1}{0.6} & \cellcolor[rgb]{0.799,0.878,0.948}\mscore{64.2}{1.0} & \cellcolor[rgb]{0.809,0.884,0.951}\mscore{\underline{75.0}}{3.4} & \cellcolor[rgb]{0.741,0.843,0.933}\mscore{\textbf{79.9}}{2.7} & \cellcolor[rgb]{0.786,0.870,0.945}\mscore{77.2}{0.3} & \cellcolor[rgb]{0.864,0.918,0.965}\mscore{\underline{68.1}}{1.4} & \cellcolor[rgb]{0.784,0.869,0.944}\mscore{82.1}{1.3} & \cellcolor[rgb]{0.790,0.872,0.946}\underline{73.7} \\
\cline{1-2}
Ours & \textbf{FORTE} & \cellcolor[rgb]{0.741,0.843,0.933}\mscore{\textbf{78.1}}{0.4} & \cellcolor[rgb]{0.741,0.843,0.933}\mscore{\textbf{68.0}}{0.4} & \cellcolor[rgb]{0.741,0.843,0.933}\mscore{\textbf{67.1}}{1.0} & \cellcolor[rgb]{0.741,0.843,0.933}\mscore{\textbf{86.6}}{5.5} & \cellcolor[rgb]{0.747,0.847,0.935}\mscore{79.4}{1.2} & \cellcolor[rgb]{0.741,0.843,0.933}\mscore{\textbf{80.1}}{0.5} & \cellcolor[rgb]{0.741,0.843,0.933}\mscore{\textbf{72.8}}{0.1} & \cellcolor[rgb]{0.741,0.843,0.933}\mscore{\textbf{84.9}}{0.9} & \cellcolor[rgb]{0.741,0.843,0.933}\textbf{77.1} \\
\bottomrule
\end{tabular}}
\end{table}

\begin{figure}[!htbp]
\centering
\includegraphics[width=\linewidth]{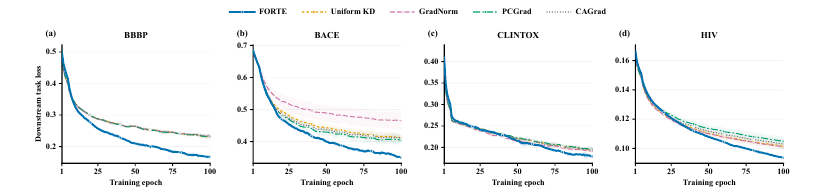}
\caption{Supervised training loss on (a) BBBP, (b) BACE, (c) CLINTOX, and (d) HIV over 100 epochs; curves show 3-seed means with $\pm$ SD bands after 5-epoch smoothing.}
\label{fig:task-conditioned-conflict-mitigation}
\end{figure}

\paragraph{Downstream Optimization Behavior.}
To examine optimization behavior, we compare the first 100 epochs of FORTE, Uniform KD, GradNorm, PCGrad, and CAGrad. Figure~\ref{fig:task-conditioned-conflict-mitigation} presents the supervised training-loss trajectories on 4 datasets, with the remaining 4 reported in Appendix~\ref{sec:additional-task-loss}. FORTE attains the lowest final mean supervised training loss on all 4 displayed datasets. Together with the test ROC-AUC results in Table~\ref{tab:classification-rocauc}, these trajectories show improvements in both predictive performance and minimization of the downstream training objective. The lower final supervised loss indicates that FORTE makes more effective progress on the downstream training objective than uniform distillation and the gradient-based alternatives.

\begin{experimentfindings}
FORTE improves prediction across all 3 pre-trained graph backbones and attains the lowest final mean supervised training loss on 7 of 8 datasets, supporting its effectiveness beyond a single architecture or task.
\end{experimentfindings}

\subsection{RQ2: Task-Conflict Resolution and Selective Routing}
\label{sec:conflict-resolution}

\researchquestion{Does FORTE selectively suppress teacher gradients that conflict with the downstream task while retaining positively aligned auxiliary supervision across molecular datasets?}

\begin{figure}[!htbp]
\centering
\includegraphics[width=\linewidth]{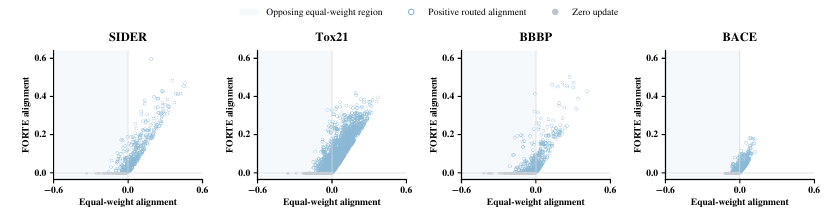}
\caption{The x- and y-axes show normalized task-aligned auxiliary components under equal-weight mixing and FORTE routing, respectively, with each point comparing the same molecule at the same checkpoint in student representation space.}
\label{fig:conflict-resolution-diagnostics}
\label{fig:conflict-alignment}
\end{figure}

To examine whether FORTE resolves directional conflicts rather than merely reducing the magnitude of auxiliary gradients, we analyze matched gradient updates at validation-selected checkpoints using GIN on SIDER, Tox21, BBBP, and BACE. Figure~\ref{fig:conflict-resolution-diagnostics} compares the alignment of each matched update under equal weighting (x-axis) with its alignment after FORTE routing (y-axis). Under equal weighting, a subset of teacher contributions opposes the supervised gradient, as indicated by the negative-alignment region. FORTE largely suppresses these conflicting contributions while retaining positively aligned auxiliary updates, suggesting that routing selectively filters harmful supervision rather than discarding auxiliary knowledge altogether.

An extended analysis of these conflict sources and the resulting task-conditioned routing behavior across datasets is provided in Appendix~\ref{sec:routing-diagnostics-eight}.

\vspace{-9pt}

\begin{experimentfindings}
Our analysis reveals that FORTE consistently removes negatively aligned teacher contributions while retaining beneficial auxiliary updates, directly validating the intended conflict-resolution behavior.
\end{experimentfindings}

\subsection{RQ3: Routing Behavior and Ablation Study}
\researchquestion{How does FORTE adapt heterogeneous teacher supervision across tasks, and how do its key routing components contribute to performance?}

Figure~\ref{fig:routing-composition} shows that FORTE assigns different proportions of auxiliary supervision to the 3 teachers across BBBP, BACE, ClinTox, and HIV. The allocations are generally consistent across seeds, although BACE exhibits greater variation. Results for the remaining datasets and additional routing diagnostics are provided in Appendix Figure~\ref{fig:routing-composition-appendix} and Section~\ref{sec:routing-diagnostics-eight}. To isolate the contribution of each routing component, we evaluate 3 ablations. We remove the teacher-to-task compatibility gate and cosine factor from the routing evidence (noted as w/o Compatibility in Tab.~\ref{tab:forte-ablation}). We replace the historical norm reference with the current per-molecule teacher-gradient norm while retaining task-relative magnitude calibration (noted as w/o EMA calibration in Tab.~\ref{tab:forte-ablation}). We normalize routing weights only over eligible teachers, assigning total mass 1 if any teacher is eligible and setting the auxiliary update to 0 otherwise (noted as w/o Null in Tab.~\ref{tab:forte-ablation}). Table~\ref{tab:forte-ablation} shows that each ablation lowers average ROC-AUC across the 24 backbone--dataset combinations; removing compatibility filtering produces the largest decrease, while calibration and abstention provide additional gains.

\par\smallskip
\noindent\begin{minipage}{\linewidth}
\captionsetup{type=figure,skip=4pt}
\centering
\includegraphics[width=\linewidth,trim=0 9bp 0 1bp,clip]{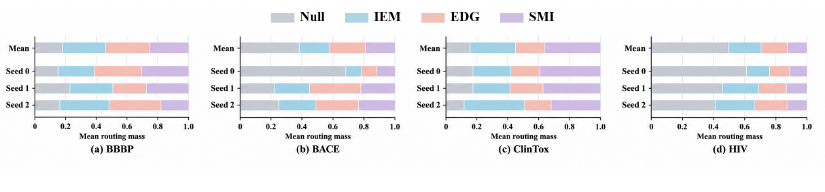}
\caption{Mean and seed-wise routing masses assigned to Null, IEM, EDG, and SMI on (a) BBBP, (b) BACE, (c) ClinTox, and (d) HIV; gray segments denote the null route.}
\label{fig:routing-composition}
\end{minipage}\par

\begin{table}[!htbp]
\caption{Component ablations across 3 student backbones and 8 classification datasets, reported as mean $\pm$ standard deviation of ROC-AUC (\%). Bold values denote the complete FORTE model.}
\label{tab:forte-ablation}
\centering
\scriptsize
\setlength{\tabcolsep}{3.5pt}
\renewcommand{\arraystretch}{1.05}
\newcommand{\ablscore}[2]{$#1\pm#2$}
\newcommand{\ablfull}[2]{{\bfseries\boldmath $#1\pm#2$}}
\resizebox{\textwidth}{!}{%
\begin{tabular}{llcccccccc}
\toprule
Backbone & Method & Tox21 & ToxCast & SIDER & ClinTox & MUV & HIV & BBBP & BACE \\
\midrule
\rowcolor{gray!12}\multirow{5}{*}{\textbf{GIN}}
 & \textbf{FORTE} & \ablfull{79.4}{0.47} & \ablfull{67.6}{0.24} & \ablfull{66.1}{0.41} & \ablfull{86.1}{3.28} & \ablfull{78.7}{0.95} & \ablfull{79.3}{3.06} & \ablfull{73.0}{5.58} & \ablfull{81.6}{1.17} \\
 & w/o Null & \ablscore{78.62}{0.79} & \ablscore{66.01}{1.98} & \ablscore{65.39}{1.29} & \ablscore{85.54}{2.94} & \ablscore{78.05}{2.20} & \ablscore{79.10}{1.86} & \ablscore{70.75}{4.63} & \ablscore{80.26}{1.05} \\
 & w/o EMA calibration & \ablscore{78.60}{0.46} & \ablscore{66.16}{0.24} & \ablscore{65.52}{0.67} & \ablscore{84.10}{3.30} & \ablscore{77.61}{2.40} & \ablscore{78.49}{1.62} & \ablscore{70.23}{3.69} & \ablscore{79.83}{1.24} \\
 & w/o Compatibility & \ablscore{76.37}{0.69} & \ablscore{64.32}{0.69} & \ablscore{59.50}{0.46} & \ablscore{68.54}{2.68} & \ablscore{76.23}{2.09} & \ablscore{75.29}{1.45} & \ablscore{68.19}{4.48} & \ablscore{80.54}{1.60} \\
 & Student only & \ablscore{76.43}{0.32} & \ablscore{63.82}{0.18} & \ablscore{60.52}{0.41} & \ablscore{66.29}{1.61} & \ablscore{74.23}{0.70} & \ablscore{77.50}{0.78} & \ablscore{66.18}{3.85} & \ablscore{79.90}{1.50} \\
\addlinespace[3pt]
\rowcolor{gray!12}\multirow{5}{*}{\textbf{MolCLR}}
 & \textbf{FORTE} & \ablfull{79.2}{0.62} & \ablfull{68.1}{0.30} & \ablfull{67.2}{0.96} & \ablfull{84.7}{3.54} & \ablfull{77.1}{2.05} & \ablfull{78.8}{0.32} & \ablfull{72.8}{3.86} & \ablfull{80.2}{5.24} \\
 & w/o Null & \ablscore{78.23}{1.15} & \ablscore{67.19}{0.40} & \ablscore{66.51}{1.27} & \ablscore{82.41}{2.61} & \ablscore{76.79}{1.48} & \ablscore{77.79}{0.27} & \ablscore{71.99}{3.95} & \ablscore{79.45}{1.85} \\
 & w/o EMA calibration & \ablscore{77.31}{0.39} & \ablscore{67.01}{0.30} & \ablscore{65.82}{1.06} & \ablscore{81.27}{6.64} & \ablscore{75.68}{1.45} & \ablscore{77.68}{0.94} & \ablscore{70.34}{2.94} & \ablscore{78.60}{1.32} \\
 & w/o Compatibility & \ablscore{75.16}{0.57} & \ablscore{63.70}{0.64} & \ablscore{61.42}{0.49} & \ablscore{69.13}{3.24} & \ablscore{72.69}{2.52} & \ablscore{76.86}{1.59} & \ablscore{66.54}{3.12} & \ablscore{75.53}{7.90} \\
 & Student only & \ablscore{75.15}{0.39} & \ablscore{63.65}{0.49} & \ablscore{60.45}{1.48} & \ablscore{64.64}{11.01} & \ablscore{68.34}{0.91} & \ablscore{73.99}{2.86} & \ablscore{64.54}{4.76} & \ablscore{74.83}{1.57} \\
\addlinespace[3pt]
\rowcolor{gray!12}\multirow{5}{*}{\textbf{Mole-BERT}}
 & \textbf{FORTE} & \ablfull{78.1}{0.41} & \ablfull{68.0}{0.39} & \ablfull{67.1}{1.03} & \ablfull{86.6}{5.50} & \ablfull{79.4}{1.22} & \ablfull{80.1}{0.50} & \ablfull{72.8}{0.12} & \ablfull{84.9}{0.91} \\
 & w/o Null & \ablscore{77.16}{0.39} & \ablscore{66.19}{0.21} & \ablscore{65.09}{0.52} & \ablscore{84.05}{5.32} & \ablscore{78.77}{0.80} & \ablscore{78.56}{1.24} & \ablscore{71.77}{0.18} & \ablscore{82.22}{1.35} \\
 & w/o EMA calibration & \ablscore{77.41}{0.53} & \ablscore{67.17}{0.43} & \ablscore{66.62}{1.10} & \ablscore{85.16}{3.05} & \ablscore{78.17}{0.95} & \ablscore{77.67}{0.46} & \ablscore{70.91}{0.16} & \ablscore{81.08}{1.22} \\
 & w/o Compatibility & \ablscore{77.38}{0.07} & \ablscore{65.18}{0.29} & \ablscore{64.59}{1.14} & \ablscore{75.17}{3.33} & \ablscore{78.08}{0.64} & \ablscore{77.26}{0.74} & \ablscore{67.85}{0.04} & \ablscore{81.66}{0.87} \\
 & Student only & \ablscore{77.51}{0.79} & \ablscore{65.47}{0.14} & \ablscore{63.91}{1.05} & \ablscore{73.63}{2.97} & \ablscore{78.31}{2.11} & \ablscore{77.24}{1.14} & \ablscore{66.51}{0.85} & \ablscore{81.86}{0.78} \\
\bottomrule
\end{tabular}}
\end{table}
\FloatBarrier

\begin{experimentfindings}
FORTE adjusts teacher participation across tasks, and removing any of its 3 routing components consistently weakens predictive performance. Compatibility filtering contributes most, while gradient calibration and the option to abstain provide further gains.
\end{experimentfindings}

\section{Conclusion}
We presented FORTE, a task-prioritized framework for heterogeneous molecular distillation that preserves 2D-only inference. By calibrating teacher gradients, suppressing task-conflicting supervision, and allowing abstention when auxiliary evidence is weak, FORTE produces task-aligned distillation updates. Experiments across 12 molecular property benchmarks and three graph backbones demonstrate consistent improvements, supporting task-conditioned teacher routing as an effective way to exploit heterogeneous molecular knowledge without increasing inference cost.

\section*{AI Use Statement}
Generative AI tools were used to assist with language editing and \LaTeX{} formatting. All technical content, mathematical derivations, claims, references, and final wording were reviewed and verified by the authors, who take full responsibility for the submission.

\FloatBarrier
\nocite{*}
\bibliographystyle{unsrtnat}
\bibliography{references}
\appendix
\clearpage
\phantomsection
\pdfbookmark[0]{Appendix}{appendix-start}
\begingroup
\parindent=0pt
{\LARGE\bfseries Appendix\par}
\vspace{14pt}
{\Large\bfseries Table of Contents\par}
\vspace{4pt}\hrule\vspace{10pt}
\makeatletter
\setcounter{tocdepth}{3}
\renewcommand*\l@section[2]{%
  \addpenalty{-\@highpenalty}\vskip 7pt
  {\bfseries\@dottedtocline{1}{0em}{1.8em}{#1}{#2}}}
\renewcommand*\l@subsection{\@dottedtocline{2}{1.8em}{2.8em}}
\renewcommand*\l@subsubsection{\@dottedtocline{3}{4.6em}{3.6em}}
\@starttoc{apc}
\makeatother
\vspace{10pt}\hrule
\endgroup
\clearpage
\makeatletter
\let\appendixOriginalAddcontentsline\addcontentsline
\renewcommand{\addcontentsline}[3]{%
  \def\appendixRequestedStream{#1}\def\appendixTocStream{toc}%
  \ifx\appendixRequestedStream\appendixTocStream
    \appendixOriginalAddcontentsline{apc}{#2}{#3}%
  \else
    \appendixOriginalAddcontentsline{#1}{#2}{#3}%
  \fi}
\makeatother

\section{Related Work}
\label{sec:related-work}

Our work is motivated by a practical tension in molecular property prediction: richer molecular representations can provide information beyond a 2D graph alone, but obtaining these representations can substantially increase data acquisition and computational costs. This has led to growing interest in how multimodal molecular information can be used in practical downstream tasks. We review this literature from three perspectives: the evolution of molecular representations for property prediction, learning from multiple molecular views, and knowledge distillation under conflicting auxiliary supervision.

\subsection{Molecular Property Prediction with Diverse Molecular Representations}

Molecular property prediction critically depends on how molecular structure is represented. Early graph-based approaches model molecules as 2D graphs, with atoms as nodes and chemical bonds as edges, and learn molecular representations through neighborhood message passing \citep{gilmer2017neural}. More expressive graph neural networks further improve the ability to distinguish molecular structures and have become widely adopted backbones for molecular property prediction \citep{xu2019powerful}. Because molecular connectivity is readily available and inexpensive to process, 2D graph models provide an attractive balance between predictive capability and computational efficiency for large-scale molecular screening. Self-supervised molecular pre-training further strengthens these representations by learning transferable structural regularities from unlabeled molecules \citep{wang2022molclr,xia2023molebert}.

Nevertheless, 2D connectivity provides only one view of a molecule. Many molecular properties are affected by geometric and physicochemical factors that are not fully specified by a topological graph. Geometry-aware models therefore incorporate interatomic distances, angular information, and directional interactions to represent three-dimensional molecular structure \citep{schutt2017schnet,klicpera2020directional}. Large-scale 3D pre-training frameworks subsequently exploit geometric information to learn transferable molecular representations \citep{liu2022graphmvp,zhou2023unimol}. Other methods use molecular images or sequence-based representations to expose structural and chemical signals that differ from those encoded by a 2D graph \citep{xiang2024iem,zheng2025llm4sd,li2025gicl}. These approaches show that changing the molecular view can change the information available to the predictor.

The resulting progression from 2D topology to geometry, images, and molecular language suggests that no single representation universally captures all information useful for molecular property prediction. At the same time, richer representations are not equally suitable for deployment. Obtaining specialized molecular views and processing them with their corresponding models can be substantially more expensive than inference from molecular connectivity alone. This motivates a training-rich, inference-light setting in which additional molecular representations contribute supervision during learning, while the deployed predictor retains the efficiency and availability advantages of a 2D graph model. FORTE operates in this setting, treating diverse molecular representations as potentially useful sources of training-time knowledge rather than mandatory inference inputs.

\subsection{Learning from Multiple Molecular Views}

The complementarity of molecular representations has motivated a parallel line of work on learning jointly from multiple molecular views. A prominent example is 2D--3D molecular representation learning, where topological and geometric information describe the same molecule from different perspectives. Existing approaches commonly employ separate encoders for different representations and encourage consistency through contrastive or predictive objectives. Such methods establish that cross-view information can enrich molecular representations beyond what is obtainable from either representation in isolation \citep{liu2022graphmvp,zhou2023unimol}.

Recent molecular representation methods also move beyond a single global embedding. They combine structural and visual signals at different levels of abstraction \citep{xiang2024iem}. They also integrate molecular and semantic information to enrich prediction \citep{li2025gicl,suryanarayanan2026multiview}. This line of work asks how complementary molecular views should be represented and fused so that the learned representation becomes more informative. It provides strong motivation for exploiting heterogeneous molecular information during learning.

Our setting addresses a different issue that emerges once heterogeneous views are used as supervision for a common downstream predictor. FORTE does not require multiple molecular views to remain available to the deployed model, nor does it aim to construct a single fused multimodal representation. Instead, models specialized on rich molecular views remain frozen teachers during distillation, whereas the final student operates only on a 2D molecular graph. Under this training configuration, the relevant problem changes: even when several views are individually informative, their induced supervisory signals need not be mutually compatible with the property objective being optimized by the student. Different teachers can produce gradients with substantially different scales, and their directions can disagree with the supervised task or with one another. Thus, the existence of complementary molecular information does not by itself determine how that information should influence a shared student update. Resolving this optimization conflict is the focus of FORTE.

\subsection{Multi-Teacher Distillation under Conflicting Supervision}

Knowledge distillation provides a natural mechanism for transferring information from richer models into a lightweight predictor. Classical knowledge distillation trains a student to reproduce softened teacher predictions \citep{hinton2015distilling}, while representation-level distillation extends supervision to intermediate features learned by the teacher \citep{romero2015fitnets}. With several teachers, multi-teacher distillation further combines knowledge from multiple networks, typically through averaging or other weighting mechanisms \citep{you2017learning}. These approaches establish the basic paradigm relevant to our setting: information accessible to expensive teachers during training can be transferred into a student that remains inexpensive at inference.

The presence of heterogeneous teachers, however, introduces an optimization problem that is not resolved by teacher aggregation alone. Conventional weighting schemes primarily determine how much each teacher contributes. Yet equal loss coefficients do not imply equal effects on the student because gradients generated by different teacher losses can differ substantially in magnitude. Adaptive weighting or normalization can mitigate this imbalance, but magnitude is only one source of interference. Even after rescaling, an auxiliary gradient can oppose the supervised task gradient and degrade the descent direction of the objective used to evaluate the student. A weighting mechanism that normalizes across the available teachers also assumes that some teacher contribution should always be retained, whereas heterogeneous supervision may require rejecting all auxiliary signals for a particular update.

These issues connect heterogeneous distillation to gradient-aware optimization. GradNorm adapts objective weights according to relative gradient magnitudes and training rates \citep{chen2018gradnorm}, while PCGrad and CAGrad address directional conflict in multi-task updates \citep{yu2020gradient,liu2021cagrad}. Pareto-based formulations instead seek a compromise among objectives \citep{sener2018multiobjective}. These methods show that interactions among learning signals should be considered at the gradient level rather than only through scalar loss weights. Their usual formulation is symmetric, however, whereas heterogeneous distillation has an asymmetric endpoint: the supervised property loss defines success and teacher matching is useful only when it supports that loss.

Prior gradient-aware auxiliary-learning methods, such as \citet{du2018adapting}, use task-gradient similarity to determine whether auxiliary supervision should be retained. But it is insufficient for heterogeneous distillation in drug discovery. In realistic molecular prediction settings, this limitation arises from two coupled sources: heterogeneous molecular modalities induce teacher gradients with substantially different magnitudes, and even a properly scaled teacher can still produce a direction that conflicts with the downstream task gradient. These effects make simple gradient-similarity filtering inadequate for coordinating multiple heterogeneous molecular teachers. FORTE is therefore designed specifically for this setting. Our result addresses a strictly different---and stronger---question: whether auxiliary distillation can accelerate optimization of the main task itself in drug discovery. \citet{du2018adapting} establish that gradient-aware auxiliary learning can preserve convergence of the main task, but do not show that auxiliary supervision accelerates convergence of the main-task loss. In contrast, although FORTE optimizes a joint supervised--distillation objective, our analysis shows that, under the stated conditions, routed distillation yields a strictly stronger contraction of the supervised task loss itself than supervised gradient descent at the same admissible step size, together with a smaller sufficient iteration budget. Theorem~B.16 answers this question affirmatively under the stated conditions: despite optimizing a joint supervised--distillation objective, FORTE achieves a strictly stronger contraction of the supervised task loss than supervised gradient descent at the same admissible step size. Thus, the distinction lies not only in the practical problem---heterogeneous molecular supervision with both scale imbalance and directional conflict, but also in the theoretical objective: FORTE shows that distillation can accelerate optimization of the downstream task that ultimately determines the deployed model.

\subsection{Positioning FORTE}

Prior representation methods explain why heterogeneous teachers can provide useful information. Multi-teacher methods explain how that information can be combined. Gradient-aware auxiliary methods explain how an auxiliary direction can be compared with a primary task. What remains is a unified rule for heterogeneous distillation that makes teacher participation conditional on task compatibility and evaluates the benefit on the primary objective itself.

FORTE fills this gap by treating heterogeneous distillation as a routing problem. It admits teacher directions according to their first-order compatibility with the downstream gradient, calibrates their influence, and allows the auxiliary route to abstain. The resulting formulation preserves 2D-only inference while making the relevant theoretical target explicit: useful auxiliary supervision should accelerate convergence of the supervised molecular property loss, rather than merely reduce a combined training loss.

\clearpage
\newcommand{\theorypage}[2]{\clearpage\phantomsection
#2%
\noindent\makebox[\linewidth][c]{\includegraphics[page=#1,height=.987\textheight]{figures/theory.pdf}}\par}
\makeatletter
\newcommand{\printedlabel}[2]{\def\@currentlabel{#1}\label{#2}}
\makeatother
\theorypage{1}{%
\addcontentsline{toc}{section}{\protect\numberline{B}Full-Data and Mini-Batch Parameter-Space Analysis}%
\addcontentsline{toc}{subsection}{\protect\numberline{B.1}Empirical objective, full-data direction, and actual mini-batch update}%
}
\theorypage{2}{%
\addcontentsline{toc}{subsection}{\protect\numberline{B.2}The correct batch-level restricted-isometry event}%
\printedlabel{B.2}{sec:batch_isometry}\printedlabel{B.2}{def:batch_rsi}\printedlabel{B.3}{lem:batch_transfer_theta}%
}
\theorypage{3}{%
}
\theorypage{4}{%
\addcontentsline{toc}{subsection}{\protect\numberline{B.3}Full-data convergence after the one-time isometry transfer}%
}
\theorypage{5}{%
\addcontentsline{toc}{subsection}{\protect\numberline{B.4}Full-data rate comparison with uniform and learned teacher weighting}%
}
\theorypage{6}{%
}
\theorypage{7}{%
}
\theorypage{8}{%
}
\theorypage{9}{%
\addcontentsline{toc}{subsubsection}{\protect\numberline{B.4.1}Distillation-accelerated convergence of the supervised task loss}%
}
\theorypage{10}{%
}
\theorypage{11}{%
}
\theorypage{12}{%
\addcontentsline{toc}{subsection}{\protect\numberline{B.5}GNN regimes in which the batch isometry holds}%
\addcontentsline{toc}{subsubsection}{\protect\numberline{B.5.1}Concrete GCN, GIN, and multilayer message-passing students}%
\printedlabel{B.5}{sec:gnn_isometry_cases}%
}
\theorypage{13}{%
}
\theorypage{14}{%
}
\theorypage{15}{%
}
\theorypage{16}{%
}
\theorypage{17}{%
}
\theorypage{18}{%
}
\theorypage{19}{%
}
\theorypage{20}{%
}
\theorypage{21}{%
}
\theorypage{22}{%
\addcontentsline{toc}{subsection}{\protect\numberline{B.6}Actual mini-batch direction and high-probability convergence}%
}
\theorypage{23}{%
}
\theorypage{24}{%
}
\theorypage{25}{%
}
\theorypage{26}{%
\addcontentsline{toc}{subsubsection}{\protect\numberline{B.6.1}Mini-batch task-loss contraction with direction error}%
}
\theorypage{27}{%
\addcontentsline{toc}{subsubsection}{\protect\numberline{B.6.2}High-probability comparison of stochastic orders}%
}
\theorypage{28}{%
}
\theorypage{29}{%
\addcontentsline{toc}{subsection}{\protect\numberline{B.7}Why the stochastic assumptions hold for bounded finite-depth GNNs}%
}
\theorypage{30}{%
}
\clearpage\setcounter{section}{2}

\setcounter{equation}{320}
\section{Additional Experimental Material}
\label{sec:experimental-appendix}

\subsection{Implementation Details}
\label{sec:implementation-details}

We use GIN, MolCLR, and Mole-BERT as the 2D molecular graph students and SMI, IEM, and EDG as the three heterogeneous teachers. The classification configuration uses five GIN message-passing layers with 300-dimensional hidden features and the final-layer representation. The three backbones load EdgePred, MolCLR-GIN, and Mole-BERT checkpoints, respectively. The pretrained teacher encoders remain frozen, and the 256-dimensional teacher representations are cached together with their availability masks. For molecule $i$, the student encoder produces a representation $\bm h_i$. For each teacher $k$, a teacher-specific projection head  $p_{\bm\psi_k}$ maps $\bm h_i$ into the corresponding teacher representation space of $\bm z_{k,i}$. Each projection head is implemented as $d\longrightarrow 512\longrightarrow 256$, consisting of a linear layer, LayerNorm, ReLU, dropout with $p=0.1$, and a second linear layer. Here, $d$ denotes the dimensionality of the student representation (e.g., $d=300$ for GIN), while all three cached teacher representations are 256-dimensional. The projection heads are optimized jointly with the student during distillation, whereas the cached teacher representations remain fixed. For FORTE routing, we use $\rho=0.99$, $c_{\max}=10$, $\gamma=0$, $\epsilon_c=\epsilon_\omega=10^{-8}$. The routing temperature $\tau$ is selected from $\{0.02, 0.05, 0.10, 0.20\}$, and the distillation strength $\lambda$ is selected from $\{0.10, 0.25, 0.50, 1.00\}$. This gives a total of $4\times4=16$ hyperparameter configurations. Hyperparameters are selected exclusively according to validation performance. The final configuration uses $\tau=0.10$, $\lambda=1.00$. All remaining FORTE parameters are kept fixed. For the main classification experiments, FORTE and the matched comparison methods use the same scaffold split, student backbone, training schedule, and random seed. Models are trained for 100 epochs with a batch size of 32 and a learning rate of $10^{-3}$. For the regression experiments reported in Table~\ref{tab:regression-rmse}, all methods are trained for 100 epochs. In both settings, model and checkpoint selection are performed exclusively on the validation set, and the test set is used only for final evaluation. We repeat each experiment with random seeds 0, 1, and 2 and report the mean and standard deviation across the three runs. The comparison methods follow the unified reproduction protocol described in Appendix~\ref{sec:competitors}.

\paragraph{Training and prediction protocol.}
As described in Section~\ref{sec:backbone},
FORTE transfers heterogeneous molecular knowledge
to a student operating on 2D molecular graphs.
Beyond the learned graph representations, the same
molecular structure also provides explicit information
about local substructures and physicochemical properties.
For classification tasks, we incorporate these two
complementary representations into the prediction
protocol without introducing additional input modalities
at inference time.

Specifically, the student is optimized using the
gradient routing strategy described in
Section~\ref{sec:routing}, and the checkpoint achieving
the highest validation ROC-AUC is retained.
In parallel with the learned graph representation,
we construct a fixed structural representation by
concatenating RDKit 2D descriptors, Morgan fingerprints
with radius 2, and MACCS keys.
An ExtraTrees ensemble is independently fitted on
these features using the labeled training samples.
This predictor is independent of the distillation
objective and does not participate in teacher routing
or gradient computation.

Since the two predictors produce scores on different
scales, we normalize their predictions using empirical
ranks computed with respect to their corresponding
validation-set score distributions.
For molecule $i$ and task $t$, the final prediction
score is given by
\begin{equation}
    s_{i,t}
    =
    \alpha_t r_{i,t}^{\mathrm{GNN}}
    +
    (1-\alpha_t)r_{i,t}^{\mathrm{str}},
\end{equation}
where $r_{i,t}^{\mathrm{GNN}}$ denotes the normalized
student prediction and $r_{i,t}^{\mathrm{str}}$
denotes the averaged normalized predictions of the
structural ensemble. The coefficient $\alpha_t$ is
selected from $\{0,0.1,\ldots,1.0\}$ independently
for each task by maximizing validation ROC-AUC.
The selected coefficients and reference distributions
remain fixed during inference.

For each task, we train three ExtraTrees classifiers
with 500 trees each, using balanced class weights,
square-root feature subsampling, and a minimum leaf
size of one. The base random seeds are $\{0,1,2\}$,
offset by the task index. The structural ensemble
is shared across student backbones and training seeds
within each dataset. For molecules with unavailable
structural descriptors, we retain the normalized
student prediction. For tasks without both classes
in the validation split, we use the structural score
whenever available. All model selection and score
combination parameters are determined exclusively
using the validation split. Test labels are reserved
for final evaluation.

\subsection{Datasets of Downstream Tasks}
\label{sec:dataset-protocol-appendix}

The ESOL, Lipo, Malaria, and CEP datasets are from
GraphMVP~\citep{liu2022graphmvp}. The other datasets are from
MoleculeNet~\citep{wu2018moleculenet}. Table~\ref{tab:benchmark-summary} summarizes the eight classification and four regression benchmarks.

\begin{table}[!htbp]
\centering
\caption{Overview of the twelve downstream molecular property benchmarks. Molecule and task counts follow the dataset releases listed in the official IEM repository~\citep{xiang2024iem}.}
\label{tab:benchmark-summary}
\small
\begin{tabular}{@{}c|lrrll@{}}
\toprule
Type & Dataset & Molecules & Tasks & Prediction target & Metric \\
\midrule
\multirow{8}{*}{Classification}
 & Tox21 & 7,831 & 12 & Toxicity in 12 biological pathways & ROC-AUC $\uparrow$\\
 & ToxCast & 8,576 & 617 & High-throughput toxicity screening & ROC-AUC $\uparrow$\\
 & SIDER & 1,427 & 27 & Adverse drug reactions & ROC-AUC $\uparrow$\\
 & ClinTox & 1,478 & 2 & Clinical toxicity and FDA approval & ROC-AUC $\uparrow$\\
 & MUV & 93,087 & 17 & Activity in imbalanced assays & ROC-AUC $\uparrow$\\
 & HIV & 41,127 & 1 & Inhibition of HIV replication & ROC-AUC $\uparrow$\\
 & BBBP & 2,039 & 1 & Blood--brain barrier penetration & ROC-AUC $\uparrow$\\
 & BACE & 1,513 & 1 & BACE-1 inhibition & ROC-AUC $\uparrow$\\
\midrule
\multirow{4}{*}{Regression}
 & ESOL & 1,128 & 1 & Aqueous solubility & RMSE $\downarrow$\\
 & Lipo & 4,200 & 1 & Lipophilicity ($\log D$, pH 7.4) & RMSE $\downarrow$\\
 & Malaria & 9,999 & 1 & Antimalarial activity & RMSE $\downarrow$\\
 & CEP & 29,978 & 1 & Clean Energy Project properties & RMSE $\downarrow$\\
\bottomrule
\end{tabular}\par
\raggedright Source: \href{https://github.com/HongxinXiang/IEM\#distillation-training-on-downstream-tasks}{IEM official dataset listing}.
\end{table}

Further descriptions of the datasets are provided below:

\begin{itemize}[leftmargin=*,itemsep=2pt,topsep=3pt]
    \item \textbf{BBBP (Blood-Brain Barrier Penetration)} records the
    relationship between drugs and barrier permeability, which is important
    for assessing whether drugs are blocked by the blood-brain barrier.
    \item \textbf{Tox21 (Toxicology in the 21st Century)} contains qualitative
    toxicity measurements of compounds on 12 different targets, including
    nuclear receptors and stress response pathways.
    \item \textbf{ClinTox} is a compound toxicity dataset that includes
    FDA-approved drugs and drugs that failed clinical trials for toxicity
    reasons.
    \item \textbf{BACE (Beta-secretase)} provides qualitative binary results
    for compounds targeting human $\beta$-secretase 1 \mbox{(BACE-1)}.
    \item \textbf{SIDER (Side Effect Resource)} is a dataset of marketed drugs
    and adverse drug reactions with 27 system organ classes.
    \item \textbf{ToxCast} extends Tox21 with toxicology data from a large
    compound library based on in vitro high-throughput screening.
    \item \textbf{HIV} provides compounds from the Drug Therapeutics Program
    AIDS Antiviral Screen that inhibit HIV replication.
    \item \textbf{ESOL} records aqueous solubility and is widely used to
    validate models that estimate solubility from molecular structure.
    \item \textbf{Lipo (Lipophilicity)} provides experimental octanol/water
    distribution coefficients ($\log D$ at pH 7.4), which affect membrane
    permeability and solubility.
    \item \textbf{Malaria} measures drug efficacy against the parasite that
    causes malaria.
    \item \textbf{CEP} is a subset of the Harvard Clean Energy Project.
\end{itemize}

\par
\begin{figure*}[!htbp]
    \centering
    \includegraphics[width=\textwidth]{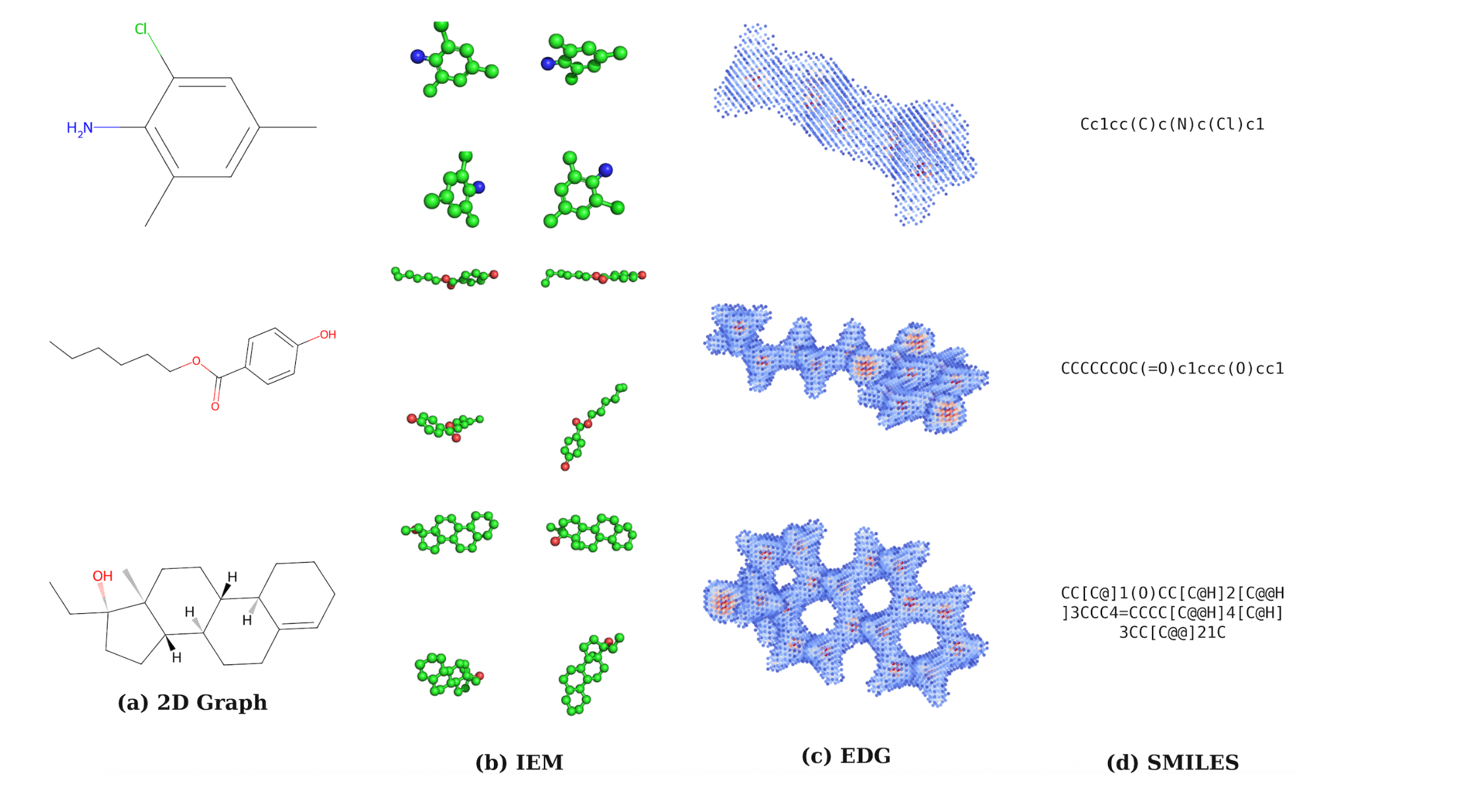}
    \caption{The same molecule is described through graph connectivity,
    conformer geometry, electron density, and a SMILES sequence.}
    \label{fig:molecular-views}
\end{figure*}

\medskip
\noindent
Figure~\ref{fig:molecular-views} illustrates the inputs associated with the
student and three teacher modalities. The 2D graph is available to the student
at training and inference time. IEM supplies image-based conformer views during
training. EDG supplies features predicted from structural images under
electron-density supervision during pre-training, rather than requiring an
electron-density map for each downstream molecule. The language teacher receives
the corresponding SMILES sequence. Only the 2D graph is required after
distillation.

\FloatBarrier

\subsection{Competitors}
\label{sec:competitors}

We compare FORTE with methods that differ in how they represent the molecule, transfer teacher knowledge, or combine multiple training signals. The methods in Tables~\ref{tab:classification-rocauc} and~\ref{tab:regression-rmse} are grouped according to their underlying mechanism. An unprefixed backbone is a student-only model, whereas a ``+'' indicates that the corresponding method is applied to that student.

\noindent\textbf{1) Student-only molecular graph models.}
\begin{itemize}[leftmargin=*,itemsep=2pt,topsep=3pt]
\item \textbf{GIN}~\citep{xu2019powerful} is a graph isomorphism network that updates each atom representation by aggregating the representations of its neighbors. Its expressive message-passing scheme provides a supervised 2D graph baseline.
\item \textbf{MolCLR}~\citep{wang2022molclr} pre-trains a molecular graph encoder with contrastive learning over augmented views of the same molecule. It tests whether teacher supervision remains useful when the student already has a representation learned from unlabeled molecular graphs.
\item \textbf{Mole-BERT}~\citep{xia2023molebert} uses context-aware atom tokenization and masked graph modeling to learn molecular representations. It provides a second pre-trained graph student with a different pre-training objective from MolCLR.
\end{itemize}

\noindent\textbf{2) Molecular knowledge distillation methods.}
\begin{itemize}[leftmargin=*,itemsep=2pt,topsep=3pt]
\item \textbf{CCMD}~\citep{zhang2022ccmd} transfers knowledge between complementary molecular modalities for property prediction. Its central idea is to use cross-modal supervision to improve a molecular representation that can be used by the downstream predictor.
\item \textbf{MolKD}~\citep{zeng2023molkd} transfers molecular knowledge from a richer teacher representation to a property-prediction student through distillation. It represents the class of methods that use a pre-trained teacher to enrich a deployable molecular predictor.
\item \textbf{IEM}~\citep{xiang2024iem} uses image-based molecular representations together with graph representations to capture molecular properties and geometric information. Its task enhancer transfers visual and geometric knowledge to the graph student.
\item \textbf{D\&D}~\citep{cho2023denoisers} uses a 3D denoising model as the teacher for a 2D molecular representation. The student can therefore receive geometric knowledge during training while retaining a 2D input path.
\end{itemize}

\noindent\textbf{3) Teacher prediction fusion.} These methods first combine the predictions of the available teachers and then train the student against the resulting target. They test whether a fused teacher prediction is sufficient for heterogeneous distillation.
\begin{itemize}[leftmargin=*,itemsep=2pt,topsep=3pt]
\item \textbf{Uniform-Fused} averages the available teacher predictions with equal weights. Every teacher contributes to the fused target regardless of its compatibility with the downstream task.
\item \textbf{MoE-Fused} forms a mixture-of-experts target using learned, sample-dependent gate weights. It allows the mixture to vary across molecules without using the downstream task gradient to determine teacher eligibility.
\end{itemize}

\noindent\textbf{4) Teacher-wise distillation loss weighting.} These methods keep a separate distillation loss for each teacher and combine the losses with scalar or sample-dependent weights. Unlike prediction fusion, they preserve the individual teacher objectives before aggregation.
\begin{itemize}[leftmargin=*,itemsep=2pt,topsep=3pt]
\item \textbf{Uniform-KD} assigns equal weights to the available teacher losses. It is the standard multi-teacher distillation control and treats all available supervision as equally useful.
\item \textbf{Learned-Gate} combines teacher losses using learned, sample-dependent gate weights. Its gate adapts the mixture from the available teacher information without explicitly measuring alignment with the task gradient.
\item \textbf{Confidence-Gate} weights each teacher according to its predictive confidence. For classification, confidence is derived from the normalized entropy of the teacher predictions, so the method selects confident teachers without directly testing whether their updates support task descent.
\end{itemize}

\noindent\textbf{5) Gradient balancing and conflict-aware optimization.} These methods operate on gradients from multiple objectives rather than only on their scalar losses. They provide controls for separating the effect of gradient magnitude balancing from FORTE's task-prioritized routing.
\begin{itemize}[leftmargin=*,itemsep=2pt,topsep=3pt]
\item \textbf{GradNorm}~\citep{chen2018gradnorm} adapts objective weights according to gradient magnitudes and relative training rates. It balances the optimization influence of the teacher objectives without making teacher participation conditional on task compatibility.
\item \textbf{PCGrad}~\citep{yu2020gradient} projects a gradient away from another objective when the two gradients conflict. It resolves pairwise conflicts among objectives, while its decision rule is based on objective gradients rather than a routed teacher-to-task contribution.
\item \textbf{CAGrad}~\citep{liu2021cagrad} constructs a conflict-averse aggregate gradient that balances improvement across objectives. It treats the objectives symmetrically, whereas the downstream property loss is the primary objective in our distillation setting.
\end{itemize}

\noindent\textbf{Reproduction Protocol for Competitors.} All comparison methods are evaluated under a unified reproduction protocol. Each model is trained for 100 epochs with three random seeds (0, 1 and 2). Within each dataset--backbone setting, all methods share the same data splits and student initialization. Batch size, learning rate and training schedule are also held fixed. Published comparison methods are reproduced using the authors' released code and the descriptions in their respective papers, with shared experimental settings standardized to this protocol. Method-specific mechanisms are retained as described above. Hyperparameters and checkpoints are selected exclusively using the validation set. The test set is reserved for final evaluation, and results are reported as mean and standard deviation across the three runs. Further training settings are provided in Appendix~\ref{sec:implementation-details}.

\subsection{Comparison with More State-of-the-Art Methods}
\label{sec:more-sota}

Table~\ref{tab:more-sota} provides a broader comparison with additional state-of-the-art methods in the GIN setting. Among the methods shown, FORTE achieves the highest average ROC-AUC across the 8 classification datasets.

\begin{table}[!htbp]
\centering
\caption{ROC-AUC (\%) performance on 8 molecular property classification datasets in the GIN setting. We report the mean and standard deviation over 3 random seeds under scaffold splitting. The Average column reports the arithmetic mean of the 8 dataset means. Best and second-best mean values are bold and underlined, respectively.}
\label{tab:more-sota}
\setlength{\tabcolsep}{3pt}
\resizebox{\linewidth}{!}{%
\begin{tabular}{@{}l*{9}{c}@{}}
\toprule
\textbf{Method} & \textbf{Tox21} & \textbf{ToxCast} & \textbf{SIDER} & \textbf{ClinTox} & \textbf{MUV} & \textbf{HIV} & \textbf{BBBP} & \textbf{BACE} & \textbf{Average}\\
\midrule
\textbf{\#Molecules} & 7831 & 8576 & 1427 & 1478 & 93087 & 41127 & 2039 & 1513 & --\\
\textbf{\#Task} & 12 & 617 & 27 & 2 & 17 & 1 & 1 & 1 & --\\
\midrule
InfoGraph~\citep{sun2020infograph} & 73.3 $\pm$ 0.6 & 61.8 $\pm$ 0.4 & 58.7 $\pm$ 0.6 & 75.4 $\pm$ 4.3 & 74.4 $\pm$ 1.8 & 74.2 $\pm$ 0.9 & 68.7 $\pm$ 0.6 & 74.3 $\pm$ 2.6 & 70.1\\
GPT-GNN~\citep{hu2020gptgnn} & 74.9 $\pm$ 0.3 & 62.5 $\pm$ 0.4 & 58.1 $\pm$ 0.3 & 58.3 $\pm$ 5.2 & 75.9 $\pm$ 2.3 & 65.2 $\pm$ 2.1 & 64.5 $\pm$ 1.4 & 77.9 $\pm$ 3.2 & 68.5\\
ContextPred~\citep{hu2020strategies} & 73.6 $\pm$ 0.3 & 62.6 $\pm$ 0.6 & 59.7 $\pm$ 1.8 & 74.0 $\pm$ 3.4 & 72.5 $\pm$ 1.5 & 75.6 $\pm$ 1.0 & 70.6 $\pm$ 1.5 & 78.8 $\pm$ 1.2 & 70.9\\
G-Contextual~\citep{rong2020grover} & 75.0 $\pm$ 0.6 & 62.8 $\pm$ 0.7 & 58.7 $\pm$ 1.0 & 60.6 $\pm$ 5.2 & 72.1 $\pm$ 0.7 & 76.3 $\pm$ 1.5 & 69.9 $\pm$ 2.1 & 79.3 $\pm$ 1.1 & 69.3\\
GraphLoG~\citep{xu2021graphmvp} & 75.0 $\pm$ 0.6 & 63.4 $\pm$ 0.6 & 59.6 $\pm$ 1.9 & 75.7 $\pm$ 2.4 & 75.5 $\pm$ 1.6 & 76.1 $\pm$ 0.8 & 68.7 $\pm$ 1.6 & 78.6 $\pm$ 1.0 & 71.6\\
FG-BERT~\citep{li2023fgbert} & \underline{78.4 $\pm$ 0.8} & \underline{66.3 $\pm$ 0.8} & 64.0 $\pm$ 0.7 & 83.2 $\pm$ 1.6 & 75.3 $\pm$ 2.4 & 77.4 $\pm$ 1.0 & 70.2 $\pm$ 0.9 & \textbf{84.5 $\pm$ 1.5} & 74.9\\
MoleculeSDE~\citep{liu2023molecule} & 76.8 $\pm$ 0.3 & 65.0 $\pm$ 0.2 & 60.8 $\pm$ 0.3 & \underline{87.0 $\pm$ 0.5} & \underline{80.9 $\pm$ 0.3} & 78.8 $\pm$ 0.9 & \underline{71.8 $\pm$ 0.7} & 79.5 $\pm$ 2.1 & 75.1\\
MoleMCL~\citep{zhang2024molemcl} & 76.2 $\pm$ 0.6 & 63.7 $\pm$ 0.2 & 59.0 $\pm$ 0.8 & 80.2 $\pm$ 1.6 & 78.2 $\pm$ 1.0 & \textbf{79.6 $\pm$ 0.5} & 67.8 $\pm$ 3.5 & 80.3 $\pm$ 0.8 & 73.1\\
MOLEBLEND~\citep{yu2024blending} & 77.8 $\pm$ 0.8 & 66.1 $\pm$ 0.0 & \underline{64.9 $\pm$ 0.3} & \textbf{87.6 $\pm$ 0.7} & 77.2 $\pm$ 2.3 & 79.0 $\pm$ 0.8 & \textbf{73.0 $\pm$ 0.8} & \underline{83.7 $\pm$ 1.4} & \underline{76.2}\\
\midrule
GIN & 76.4 $\pm$ 0.3 & 63.8 $\pm$ 0.2 & 60.5 $\pm$ 0.4 & 66.3 $\pm$ 1.6 & 74.2 $\pm$ 0.7 & 77.5 $\pm$ 0.8 & 66.2 $\pm$ 3.9 & 79.9 $\pm$ 1.5 & 70.6\\
+Du-GCS~\citep{du2018adapting} & 76.7 $\pm$ 1.1 & 64.7 $\pm$ 1.3 & 60.1 $\pm$ 0.5 & 63.7 $\pm$ 3.4 & 76.1 $\pm$ 2.9 & 76.2 $\pm$ 1.8 & 65.7 $\pm$ 0.6 & 79.8 $\pm$ 1.4 & 70.4\\
+MoE-Fused & 76.8 $\pm$ 1.0 & 64.0 $\pm$ 1.3 & 60.5 $\pm$ 0.3 & 63.2 $\pm$ 0.7 & 77.7 $\pm$ 1.9 & 78.2 $\pm$ 1.7 & 68.0 $\pm$ 2.5 & 80.1 $\pm$ 0.8 & 71.1\\
+Confidence-Gate & 76.6 $\pm$ 0.6 & 63.6 $\pm$ 0.2 & 60.9 $\pm$ 0.7 & 61.4 $\pm$ 1.1 & 76.1 $\pm$ 2.5 & 77.4 $\pm$ 1.4 & 66.0 $\pm$ 1.7 & 79.9 $\pm$ 0.8 & 70.2\\
+CAGrad~\citep{liu2021cagrad} & 75.8 $\pm$ 0.8 & 64.0 $\pm$ 0.6 & 60.7 $\pm$ 0.7 & 66.5 $\pm$ 4.8 & 70.8 $\pm$ 1.9 & 77.8 $\pm$ 1.5 & 70.7 $\pm$ 1.9 & 79.3 $\pm$ 0.3 & 70.7\\
+D\&D~\citep{cho2023denoisers} & 76.3 $\pm$ 0.2 & 64.4 $\pm$ 0.1 & 60.0 $\pm$ 0.2 & 65.6 $\pm$ 1.6 & \textbf{81.0 $\pm$ 1.1} & 77.4 $\pm$ 1.2 & 64.6 $\pm$ 2.9 & 80.7 $\pm$ 2.0 & 71.3\\
+FORTE & \textbf{79.4 $\pm$ 0.5} & \textbf{67.6 $\pm$ 0.2} & \textbf{66.1 $\pm$ 0.4} & 86.1 $\pm$ 3.3 & 78.7 $\pm$ 1.0 & \underline{79.3 $\pm$ 3.1} & \textbf{73.0 $\pm$ 5.6} & 81.6 $\pm$ 1.2 & \textbf{76.5}\\
\bottomrule
\end{tabular}}
\end{table}
\FloatBarrier

\subsection{Teacher Sources and Feature Extraction}
\label{sec:teacher-details}

\begingroup
\emergencystretch=4em
\paragraph{Pre-trained weight sources.}
 We use existing pre-trained weights for all three heterogeneous teachers and do not pre-train their encoders as part of FORTE. The conformational-image teacher IEM is initialized from the author-released \href{https://github.com/HongxinXiang/IEM}{\texttt{IEM.pth}} checkpoint of Xiang et al.~\citep{xiang2024iem}. The electron-density-aware teacher EDG uses the author-released \href{https://github.com/HongxinXiang/EDG}{\texttt{ED-aware-Teacher.pth}} checkpoint, which contains the \texttt{ED\_teacher} encoder and \texttt{EDPredictor} weights~\citep{xiang2025edg}. The SMILES teacher SMI is initialized from the public \href{https://huggingface.co/DeepChem/ChemBERTa-77M-MTR}{\texttt{DeepChem/\allowbreak ChemBERTa-\allowbreak 77M-\allowbreak MTR}} checkpoint, following the ChemBERTa family of SMILES encoders~\citep{chithrananda2020chemberta}. These source checkpoints remain frozen during feature extraction.\par
\endgroup

\paragraph{How the source weights were pre-trained.}
 The three checkpoints encode different forms of molecular knowledge. The ChemBERTa weights were learned from SMILES sequences using large-scale molecular language pre-training. The released ChemBERTa resources use a corpus of 77 million PubChem SMILES strings~\citep{chithrananda2020chemberta}. IEM was pre-trained on two-dimensional and multi-view three-dimensional molecular images~\citep{xiang2024iem}. Its objectives combine cross-view contrastive learning with prediction of molecular properties and geometric quantities. These geometric quantities include atom distances and bond distances. EDG was pre-trained on two million molecules to transfer electron-density information into a structural-image encoder~\citep{xiang2025edg}. Its \texttt{EDPredictor} maps pooled structural-image features toward electron-density representations extracted from DFT-derived supervision. These original pre-training procedures produce the weights that we load. They are not repeated in our downstream experiments.

\paragraph{SMI feature extraction.}
 Each molecule is represented by its SMILES string and tokenized with the released ChemBERTa tokenizer. The frozen encoder produces a sequence of hidden states. We use the final hidden state of the leading token as the raw SMI feature, rather than using property predictions or task logits. No image or molecular conformation is required for this teacher.

\paragraph{IEM feature extraction.}
A molecule's SMILES string is used to construct a three-dimensional conformation. The conformation is rendered into multiple molecular images from different viewpoints. The frozen ResNet18-based \texttt{image3d\_teacher} from the released IEM checkpoint encodes each view. Images are resized to $224\times224$ pixels and processed with fixed ImageNet normalization. For the available views $\mathcal V_i$ of molecule $i$, the raw teacher feature is
\begin{equation}
\bm x_{\mathrm{IEM},i}^{\mathrm{raw}}=\frac{1}{|\mathcal V_i|}\sum_{v\in\mathcal V_i} E_{\mathrm{IEM}}(x_{iv}),
\end{equation}
where $x_{iv}$ is a rendered view and $E_{\mathrm{IEM}}$ is frozen. The downstream cache uses the pooled feature from the 3D image branch. It does not use the auxiliary prediction heads from IEM pre-training.

\paragraph{EDG feature extraction.}
EDG also starts from multi-view structural images rendered from a molecular conformation. The released checkpoint contains the frozen image encoder \texttt{ED\_teacher} and its \texttt{EDPredictor}. Their original pre-training objective matches the predicted representation to a DFT-derived electron-density target:
\begin{equation}
\mathcal{L}_{\mathrm{EDG}}=\operatorname{MSE}\!\left(P_{\mathrm{ED}}\!\left(\frac{1}{|\mathcal V_i|}\sum_{v\in\mathcal V_i} E_{\mathrm{ED}}(x_{iv})\right),z_i^{\mathrm{DFT\text{-}ED}}\right).
\end{equation}
Here $E_{\mathrm{ED}}$ denotes the structural-image encoder, $P_{\mathrm{ED}}$ the density-feature predictor, and $z_i^{\mathrm{DFT\text{-}ED}}$ the pre-training target representation. Electron density is therefore the supervision used to create the released weights. It is not a raw input required by FORTE. During downstream feature extraction, we average the structural-image features and apply the frozen \texttt{EDPredictor}. This produces a 768-dimensional electron-density-aware feature. No new DFT electron-density calculation is performed for a downstream molecule.

\subsection{Regression Results}
\label{sec:regression-results}

We further evaluate FORTE on four regression benchmarks.
Table~\ref{tab:regression-rmse} reports the corresponding RMSE results. FORTE
obtains the lowest RMSE in 11 of 12 backbone--dataset settings. The maximum
relative reduction over the corresponding 2D student is 9.95\%. The only
exception is CEP with Mole-BERT, where IEM gives a lower RMSE. These results
show that the benefit of teacher routing extends beyond classification while
preserving the 2D inference path.

\begin{table}[!htbp]
\centering
\caption{Regression RMSE on four molecular benchmarks with GIN, MolCLR, and Mole-BERT students.}
\label{tab:regression-rmse}
\definecolor{stdtext}{HTML}{4A5562}
\definecolor{gaintext}{HTML}{666666}
\newcommand{\mscore}[2]{#1\raisebox{-.2ex}{\textcolor{stdtext}{\scriptsize\,$\pm$#2}}}
\newcommand{\mgain}[1]{\hspace{1.2em}\makebox[2em][r]{\textcolor{gaintext}{\tiny #1}}}
\small
\setlength{\tabcolsep}{3.5pt}
\setlength{\aboverulesep}{1pt}
\setlength{\belowrulesep}{1pt}
\renewcommand{\arraystretch}{1.11}
\resizebox{\linewidth}{!}{%
\begin{tabular}{@{}c|c|cccc@{}}
\toprule
\textbf{Type} & \textbf{Method} & \textbf{ESOL} & \textbf{Lipophilicity} & \textbf{Malaria} & \textbf{CEP} \\
\midrule
Student & \textbf{GIN} & \cellcolor[rgb]{0.897,0.944,0.864}\mscore{1.38}{0.04}\mgain{} & \cellcolor[rgb]{0.852,0.920,0.806}\mscore{0.80}{0.02}\mgain{} & \cellcolor[rgb]{0.907,0.949,0.878}\mscore{1.11}{0.01}\mgain{} & \cellcolor[rgb]{0.810,0.897,0.751}\mscore{1.37}{0.04}\mgain{} \\
\cmidrule{1-2}
\multirow{2}{*}{Fusion} & +Uniform-Fused & \cellcolor[rgb]{0.835,0.910,0.783}\mscore{1.34}{0.02}\mgain{0.04} & \cellcolor[rgb]{0.814,0.899,0.756}\mscore{\underline{0.77}}{0.00}\mgain{0.04} & \cellcolor[rgb]{0.885,0.937,0.849}\mscore{1.10}{0.01}\mgain{0.01} & \cellcolor[rgb]{0.811,0.897,0.751}\mscore{1.37}{0.02}\mgain{0.00} \\
 & +MoE-Fused & \cellcolor[rgb]{0.875,0.932,0.836}\mscore{1.36}{0.02}\mgain{0.01} & \cellcolor[rgb]{0.825,0.905,0.770}\mscore{0.78}{0.01}\mgain{0.03} & \cellcolor[rgb]{0.900,0.946,0.869}\mscore{1.10}{0.01}\mgain{0.00} & \cellcolor[rgb]{0.811,0.897,0.752}\mscore{1.37}{0.05}\mgain{0.00} \\
\cmidrule{1-2}
\multirow{3}{*}{\shortstack{Loss\\weighting}} & +Uniform-KD & \cellcolor[rgb]{0.878,0.934,0.840}\mscore{1.37}{0.03}\mgain{0.01} & \cellcolor[rgb]{0.817,0.900,0.759}\mscore{0.77}{0.00}\mgain{0.03} & \cellcolor[rgb]{0.889,0.940,0.854}\mscore{1.10}{0.01}\mgain{0.01} & \cellcolor[rgb]{0.809,0.896,0.749}\mscore{\underline{1.37}}{0.03}\mgain{0.00} \\
 & +Learned-Gate & \cellcolor[rgb]{0.847,0.917,0.799}\mscore{1.35}{0.03}\mgain{0.03} & \cellcolor[rgb]{0.826,0.905,0.771}\mscore{0.78}{0.01}\mgain{0.03} & \cellcolor[rgb]{0.909,0.951,0.881}\mscore{1.11}{0.02}\mgain{0.00} & \cellcolor[rgb]{0.811,0.897,0.752}\mscore{1.37}{0.03}\mgain{0.00} \\
 & +Confidence-Gate & \cellcolor[rgb]{0.860,0.924,0.815}\mscore{1.35}{0.04}\mgain{0.02} & \cellcolor[rgb]{0.822,0.903,0.766}\mscore{0.77}{0.01}\mgain{0.03} & \cellcolor[rgb]{0.900,0.946,0.869}\mscore{1.10}{0.01}\mgain{0.00} & \cellcolor[rgb]{0.813,0.898,0.754}\mscore{1.38}{0.03}\mgain{-0.01} \\
\cmidrule{1-2}
\multirow{3}{*}{\shortstack{Gradient\\optimization}} & +GradNorm & \cellcolor[rgb]{0.846,0.916,0.797}\mscore{1.35}{0.01}\mgain{0.03} & \cellcolor[rgb]{0.817,0.900,0.759}\mscore{0.77}{0.00}\mgain{0.03} & \cellcolor[rgb]{0.889,0.940,0.854}\mscore{1.10}{0.01}\mgain{0.01} & \cellcolor[rgb]{0.816,0.900,0.758}\mscore{1.38}{0.03}\mgain{-0.01} \\
 & +PCGrad & \cellcolor[rgb]{0.847,0.917,0.799}\mscore{1.35}{0.03}\mgain{0.03} & \cellcolor[rgb]{0.818,0.901,0.760}\mscore{0.77}{0.01}\mgain{0.03} & \cellcolor[rgb]{0.880,0.935,0.843}\mscore{1.09}{0.01}\mgain{0.01} & \cellcolor[rgb]{0.815,0.899,0.757}\mscore{1.38}{0.03}\mgain{-0.01} \\
 & +CAGrad & \cellcolor[rgb]{0.809,0.896,0.748}\mscore{\underline{1.32}}{0.02}\mgain{0.06} & \cellcolor[rgb]{0.821,0.903,0.764}\mscore{0.77}{0.00}\mgain{0.03} & \cellcolor[rgb]{0.874,0.931,0.834}\mscore{\underline{1.09}}{0.00}\mgain{0.01} & \cellcolor[rgb]{0.817,0.901,0.760}\mscore{1.39}{0.01}\mgain{-0.02} \\
\cmidrule{1-2}
\multirow{4}{*}{\shortstack{Molecular\\distillation}} & +CCMD & \cellcolor[rgb]{1.000,1.000,1.000}\mscore{1.45}{0.03}\mgain{-0.07} & \cellcolor[rgb]{1.000,1.000,1.000}\mscore{0.94}{0.04}\mgain{-0.14} & \cellcolor[rgb]{1.000,1.000,1.000}\mscore{1.15}{0.03}\mgain{-0.04} & \cellcolor[rgb]{1.000,1.000,1.000}\mscore{1.81}{0.00}\mgain{-0.44} \\
 & +MolKD & \cellcolor[rgb]{0.935,0.965,0.915}\mscore{1.40}{0.06}\mgain{-0.03} & \cellcolor[rgb]{0.852,0.920,0.806}\mscore{0.80}{0.02}\mgain{0.00} & \cellcolor[rgb]{0.940,0.968,0.921}\mscore{1.12}{0.02}\mgain{-0.01} & \cellcolor[rgb]{0.830,0.907,0.776}\mscore{1.42}{0.01}\mgain{-0.04} \\
 & +IEM & \cellcolor[rgb]{0.867,0.928,0.826}\mscore{1.36}{0.04}\mgain{0.02} & \cellcolor[rgb]{0.827,0.906,0.772}\mscore{0.78}{0.01}\mgain{0.02} & \cellcolor[rgb]{0.927,0.960,0.904}\mscore{1.12}{0.01}\mgain{-0.01} & \cellcolor[rgb]{0.810,0.897,0.751}\mscore{1.37}{0.01}\mgain{0.00} \\
 & +D\&D & \cellcolor[rgb]{0.991,0.995,0.988}\mscore{1.44}{0.06}\mgain{-0.06} & \cellcolor[rgb]{0.905,0.948,0.875}\mscore{0.85}{0.03}\mgain{-0.05} & \cellcolor[rgb]{0.927,0.960,0.904}\mscore{1.12}{0.01}\mgain{-0.01} & \cellcolor[rgb]{0.884,0.937,0.847}\mscore{1.54}{0.01}\mgain{-0.17} \\
\cmidrule{1-2}
Ours & \textbf{FORTE} & \cellcolor[rgb]{0.776,0.878,0.706}\mscore{\textbf{1.30}}{0.01}\mgain{0.08} & \cellcolor[rgb]{0.776,0.878,0.706}\mscore{\textbf{0.73}}{0.01}\mgain{0.07} & \cellcolor[rgb]{0.776,0.878,0.706}\mscore{\textbf{1.05}}{0.00}\mgain{0.06} & \cellcolor[rgb]{0.776,0.878,0.706}\mscore{\textbf{1.29}}{0.02}\mgain{0.08} \\
\midrule
Student & \textbf{MolCLR} & \cellcolor[rgb]{0.994,0.958,0.936}\mscore{1.48}{0.08}\mgain{} & \cellcolor[rgb]{0.991,0.935,0.900}\mscore{0.80}{0.02}\mgain{} & \cellcolor[rgb]{0.986,0.900,0.846}\mscore{1.11}{0.01}\mgain{} & \cellcolor[rgb]{0.980,0.853,0.773}\mscore{1.39}{0.03}\mgain{} \\
\cmidrule{1-2}
\multirow{2}{*}{Fusion} & +Uniform-Fused & \cellcolor[rgb]{0.978,0.839,0.752}\mscore{1.37}{0.02}\mgain{0.11} & \cellcolor[rgb]{0.986,0.895,0.839}\mscore{0.78}{0.02}\mgain{0.02} & \cellcolor[rgb]{0.985,0.890,0.830}\mscore{1.10}{0.01}\mgain{0.01} & \cellcolor[rgb]{0.981,0.861,0.787}\mscore{1.41}{0.06}\mgain{-0.01} \\
 & +MoE-Fused & \cellcolor[rgb]{0.979,0.847,0.764}\mscore{1.38}{0.06}\mgain{0.10} & \cellcolor[rgb]{0.989,0.919,0.875}\mscore{0.79}{0.01}\mgain{0.01} & \cellcolor[rgb]{0.985,0.888,0.828}\mscore{1.10}{0.01}\mgain{0.01} & \cellcolor[rgb]{0.981,0.856,0.779}\mscore{1.40}{0.04}\mgain{-0.01} \\
\cmidrule{1-2}
\multirow{3}{*}{\shortstack{Loss\\weighting}} & +Uniform-KD & \cellcolor[rgb]{0.984,0.883,0.820}\mscore{1.41}{0.06}\mgain{0.07} & \cellcolor[rgb]{0.987,0.906,0.856}\mscore{0.79}{0.01}\mgain{0.02} & \cellcolor[rgb]{0.985,0.886,0.825}\mscore{1.10}{0.01}\mgain{0.01} & \cellcolor[rgb]{0.983,0.874,0.806}\mscore{1.43}{0.04}\mgain{-0.03} \\
 & +Learned-Gate & \cellcolor[rgb]{0.985,0.886,0.825}\mscore{1.41}{0.04}\mgain{0.07} & \cellcolor[rgb]{0.981,0.861,0.786}\mscore{\underline{0.76}}{0.02}\mgain{0.04} & \cellcolor[rgb]{0.985,0.886,0.825}\mscore{1.10}{0.00}\mgain{0.01} & \cellcolor[rgb]{0.982,0.864,0.791}\mscore{1.41}{0.05}\mgain{-0.02} \\
 & +Confidence-Gate & \cellcolor[rgb]{0.976,0.819,0.722}\mscore{\underline{1.35}}{0.04}\mgain{0.13} & \cellcolor[rgb]{0.986,0.899,0.845}\mscore{0.78}{0.01}\mgain{0.02} & \cellcolor[rgb]{0.984,0.880,0.815}\mscore{\underline{1.09}}{0.00}\mgain{0.01} & \cellcolor[rgb]{0.979,0.843,0.759}\mscore{\underline{1.38}}{0.03}\mgain{0.01} \\
\cmidrule{1-2}
\multirow{3}{*}{\shortstack{Gradient\\optimization}} & +GradNorm & \cellcolor[rgb]{0.980,0.852,0.773}\mscore{1.38}{0.07}\mgain{0.10} & \cellcolor[rgb]{0.983,0.875,0.808}\mscore{0.77}{0.01}\mgain{0.03} & \cellcolor[rgb]{0.986,0.898,0.843}\mscore{1.11}{0.02}\mgain{0.00} & \cellcolor[rgb]{0.981,0.862,0.788}\mscore{1.41}{0.04}\mgain{-0.01} \\
 & +PCGrad & \cellcolor[rgb]{0.980,0.852,0.773}\mscore{1.38}{0.04}\mgain{0.10} & \cellcolor[rgb]{0.986,0.897,0.842}\mscore{0.78}{0.01}\mgain{0.02} & \cellcolor[rgb]{0.984,0.880,0.815}\mscore{\underline{1.09}}{0.01}\mgain{0.01} & \cellcolor[rgb]{0.979,0.848,0.765}\mscore{1.39}{0.01}\mgain{0.01} \\
 & +CAGrad & \cellcolor[rgb]{0.984,0.883,0.820}\mscore{1.41}{0.10}\mgain{0.07} & \cellcolor[rgb]{0.988,0.908,0.858}\mscore{0.79}{0.01}\mgain{0.01} & \cellcolor[rgb]{0.984,0.880,0.815}\mscore{\underline{1.09}}{0.00}\mgain{0.01} & \cellcolor[rgb]{0.983,0.873,0.805}\mscore{1.43}{0.02}\mgain{-0.03} \\
\cmidrule{1-2}
\multirow{4}{*}{\shortstack{Molecular\\distillation}} & +CCMD & \cellcolor[rgb]{0.985,0.886,0.825}\mscore{1.41}{0.04}\mgain{0.07} & \cellcolor[rgb]{1.000,1.000,1.000}\mscore{0.84}{0.03}\mgain{-0.04} & \cellcolor[rgb]{1.000,1.000,1.000}\mscore{1.17}{0.00}\mgain{-0.06} & \cellcolor[rgb]{1.000,1.000,1.000}\mscore{1.63}{0.02}\mgain{-0.23} \\
 & +MolKD & \cellcolor[rgb]{0.986,0.896,0.841}\mscore{1.42}{0.07}\mgain{0.06} & \cellcolor[rgb]{0.987,0.906,0.856}\mscore{0.79}{0.01}\mgain{0.02} & \cellcolor[rgb]{0.987,0.901,0.848}\mscore{1.11}{0.01}\mgain{0.00} & \cellcolor[rgb]{0.983,0.871,0.801}\mscore{1.42}{0.05}\mgain{-0.03} \\
 & +IEM & \cellcolor[rgb]{1.000,1.000,1.000}\mscore{1.51}{0.15}\mgain{-0.04} & \cellcolor[rgb]{0.994,0.955,0.931}\mscore{0.81}{0.02}\mgain{-0.01} & \cellcolor[rgb]{0.988,0.908,0.859}\mscore{1.11}{0.01}\mgain{-0.01} & \cellcolor[rgb]{0.983,0.873,0.804}\mscore{1.43}{0.01}\mgain{-0.03} \\
 & +D\&D & \cellcolor[rgb]{0.991,0.936,0.902}\mscore{1.46}{0.10}\mgain{0.02} & \cellcolor[rgb]{1.000,0.996,0.994}\mscore{0.84}{0.04}\mgain{-0.03} & \cellcolor[rgb]{0.987,0.906,0.856}\mscore{1.11}{0.02}\mgain{0.00} & \cellcolor[rgb]{0.992,0.942,0.910}\mscore{1.53}{0.02}\mgain{-0.14} \\
\cmidrule{1-2}
Ours & \textbf{FORTE} & \cellcolor[rgb]{0.973,0.796,0.686}\mscore{\textbf{1.33}}{0.01}\mgain{0.15} & \cellcolor[rgb]{0.973,0.796,0.686}\mscore{\textbf{0.72}}{0.01}\mgain{0.08} & \cellcolor[rgb]{0.973,0.796,0.686}\mscore{\textbf{1.04}}{0.00}\mgain{0.06} & \cellcolor[rgb]{0.973,0.796,0.686}\mscore{\textbf{1.30}}{0.01}\mgain{0.09} \\
\midrule
Student & \textbf{Mole-BERT} & \cellcolor[rgb]{0.772,0.862,0.941}\mscore{1.09}{0.01}\mgain{} & \cellcolor[rgb]{0.778,0.865,0.943}\mscore{0.72}{0.01}\mgain{} & \cellcolor[rgb]{0.946,0.967,0.986}\mscore{1.13}{0.00}\mgain{} & \cellcolor[rgb]{0.744,0.845,0.934}\mscore{\underline{1.35}}{0.01}\mgain{} \\
\cmidrule{1-2}
\multirow{2}{*}{Fusion} & +Uniform-Fused & \cellcolor[rgb]{0.781,0.868,0.944}\mscore{1.10}{0.06}\mgain{-0.01} & \cellcolor[rgb]{0.764,0.857,0.939}\mscore{0.71}{0.01}\mgain{0.01} & \cellcolor[rgb]{0.883,0.929,0.970}\mscore{1.10}{0.01}\mgain{0.02} & \cellcolor[rgb]{0.754,0.851,0.937}\mscore{1.36}{0.01}\mgain{-0.02} \\
 & +MoE-Fused & \cellcolor[rgb]{0.777,0.865,0.943}\mscore{1.09}{0.05}\mgain{-0.01} & \cellcolor[rgb]{0.763,0.856,0.939}\mscore{0.71}{0.00}\mgain{0.01} & \cellcolor[rgb]{0.896,0.937,0.973}\mscore{1.11}{0.03}\mgain{0.02} & \cellcolor[rgb]{0.748,0.847,0.935}\mscore{1.35}{0.01}\mgain{-0.01} \\
\cmidrule{1-2}
\multirow{3}{*}{\shortstack{Loss\\weighting}} & +Uniform-KD & \cellcolor[rgb]{0.785,0.869,0.945}\mscore{1.11}{0.06}\mgain{-0.02} & \cellcolor[rgb]{0.763,0.856,0.939}\mscore{0.71}{0.01}\mgain{0.01} & \cellcolor[rgb]{0.886,0.931,0.971}\mscore{1.10}{0.01}\mgain{0.02} & \cellcolor[rgb]{0.753,0.850,0.936}\mscore{1.36}{0.01}\mgain{-0.02} \\
 & +Learned-Gate & \cellcolor[rgb]{0.775,0.864,0.942}\mscore{1.09}{0.05}\mgain{-0.01} & \cellcolor[rgb]{0.765,0.858,0.940}\mscore{0.71}{0.01}\mgain{0.01} & \cellcolor[rgb]{0.883,0.929,0.970}\mscore{1.10}{0.01}\mgain{0.02} & \cellcolor[rgb]{0.747,0.847,0.935}\mscore{1.35}{0.01}\mgain{-0.01} \\
 & +Confidence-Gate & \cellcolor[rgb]{0.753,0.850,0.936}\mscore{\underline{1.06}}{0.01}\mgain{0.03} & \cellcolor[rgb]{0.763,0.856,0.939}\mscore{0.71}{0.01}\mgain{0.01} & \cellcolor[rgb]{0.875,0.924,0.968}\mscore{\underline{1.10}}{0.00}\mgain{0.03} & \cellcolor[rgb]{0.748,0.848,0.935}\mscore{1.35}{0.01}\mgain{-0.01} \\
\cmidrule{1-2}
\multirow{3}{*}{\shortstack{Gradient\\optimization}} & +GradNorm & \cellcolor[rgb]{0.781,0.867,0.944}\mscore{1.10}{0.05}\mgain{-0.01} & \cellcolor[rgb]{0.763,0.856,0.939}\mscore{0.71}{0.01}\mgain{0.01} & \cellcolor[rgb]{0.875,0.924,0.968}\mscore{\underline{1.10}}{0.01}\mgain{0.03} & \cellcolor[rgb]{0.750,0.849,0.936}\mscore{1.36}{0.01}\mgain{-0.01} \\
 & +PCGrad & \cellcolor[rgb]{0.778,0.865,0.943}\mscore{1.09}{0.06}\mgain{-0.01} & \cellcolor[rgb]{0.762,0.856,0.939}\mscore{\underline{0.71}}{0.01}\mgain{0.01} & \cellcolor[rgb]{0.896,0.937,0.973}\mscore{1.11}{0.01}\mgain{0.02} & \cellcolor[rgb]{0.753,0.850,0.936}\mscore{1.36}{0.01}\mgain{-0.02} \\
 & +CAGrad & \cellcolor[rgb]{0.776,0.864,0.942}\mscore{1.09}{0.06}\mgain{-0.01} & \cellcolor[rgb]{0.764,0.857,0.939}\mscore{0.71}{0.01}\mgain{0.01} & \cellcolor[rgb]{0.891,0.934,0.972}\mscore{1.11}{0.01}\mgain{0.02} & \cellcolor[rgb]{0.759,0.854,0.938}\mscore{1.38}{0.02}\mgain{-0.03} \\
\cmidrule{1-2}
\multirow{4}{*}{\shortstack{Molecular\\distillation}} & +CCMD & \cellcolor[rgb]{1.000,1.000,1.000}\mscore{1.44}{0.01}\mgain{-0.36} & \cellcolor[rgb]{1.000,1.000,1.000}\mscore{0.93}{0.03}\mgain{-0.21} & \cellcolor[rgb]{1.000,1.000,1.000}\mscore{1.15}{0.01}\mgain{-0.02} & \cellcolor[rgb]{1.000,1.000,1.000}\mscore{1.84}{0.02}\mgain{-0.49} \\
 & +MolKD & \cellcolor[rgb]{0.792,0.874,0.946}\mscore{1.12}{0.03}\mgain{-0.03} & \cellcolor[rgb]{0.781,0.867,0.944}\mscore{0.72}{0.01}\mgain{0.00} & \cellcolor[rgb]{0.921,0.952,0.980}\mscore{1.12}{0.01}\mgain{0.01} & \cellcolor[rgb]{0.772,0.862,0.941}\mscore{1.40}{0.00}\mgain{-0.05} \\
 & +IEM & \cellcolor[rgb]{0.778,0.865,0.943}\mscore{1.09}{0.01}\mgain{-0.01} & \cellcolor[rgb]{0.788,0.872,0.945}\mscore{0.73}{0.01}\mgain{-0.01} & \cellcolor[rgb]{1.000,1.000,1.000}\mscore{1.15}{0.02}\mgain{-0.02} & \cellcolor[rgb]{0.741,0.843,0.933}\mscore{\textbf{1.34}}{0.01}\mgain{0.01} \\
 & +D\&D & \cellcolor[rgb]{0.785,0.869,0.945}\mscore{1.11}{0.03}\mgain{-0.02} & \cellcolor[rgb]{0.783,0.869,0.944}\mscore{0.73}{0.00}\mgain{-0.01} & \cellcolor[rgb]{0.975,0.985,0.994}\mscore{1.14}{0.02}\mgain{-0.01} & \cellcolor[rgb]{0.875,0.924,0.968}\mscore{1.60}{0.01}\mgain{-0.25} \\
\cmidrule{1-2}
Ours & \textbf{FORTE} & \cellcolor[rgb]{0.741,0.843,0.933}\mscore{\textbf{1.04}}{0.02}\mgain{0.05} & \cellcolor[rgb]{0.741,0.843,0.933}\mscore{\textbf{0.69}}{0.00}\mgain{0.04} & \cellcolor[rgb]{0.741,0.843,0.933}\mscore{\textbf{1.05}}{0.00}\mgain{0.07} & \cellcolor[rgb]{0.761,0.855,0.938}\mscore{1.38}{0.01}\mgain{-0.03} \\
\bottomrule
\end{tabular}}
\end{table}

\begin{figure}[!htbp]
    \centering
    \includegraphics[width=\textwidth]{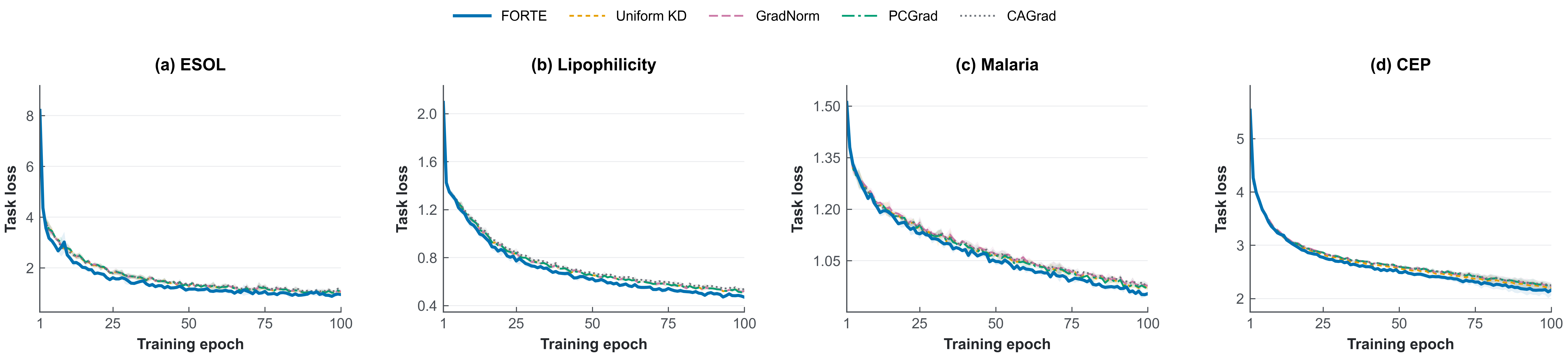}
    \caption{(a) ESOL, (b) Lipophilicity, (c) Malaria, and (d) CEP:
    task-loss trajectories of FORTE and four distillation baselines
    over 100 training epochs. FORTE ends with the lowest plotted task
    loss on each dataset, with clearer separation on ESOL and Lipophilicity
    than on Malaria and CEP.}
    \label{fig:regression-task-loss}
\end{figure}

\paragraph{Downstream optimization on regression tasks.}
To examine whether the optimization behavior extends to regression,
we compare the task-loss trajectories of FORTE, Uniform KD, GradNorm,
PCGrad, and CAGrad on ESOL, Lipophilicity, Malaria, and CEP
in Figure~\ref{fig:regression-task-loss}.
We observe a rapid initial decrease for all methods, followed by more
gradual improvement over the remaining training epochs.
FORTE generally follows a lower trajectory during the middle and late
stages and ends with the lowest plotted task loss on all four datasets.
The separation is more visible on ESOL and Lipophilicity, while the
curves remain closer on Malaria and CEP.
These trajectories support improved late-stage task optimization across
the four regression tasks, complementing the test RMSE comparison in
Table~\ref{tab:regression-rmse} rather than replacing it.

\FloatBarrier

\subsection{Additional Task-Loss Trajectories}\label{sec:additional-task-loss}
\begin{figure}[!htbp]\centering
\includegraphics[width=\linewidth]{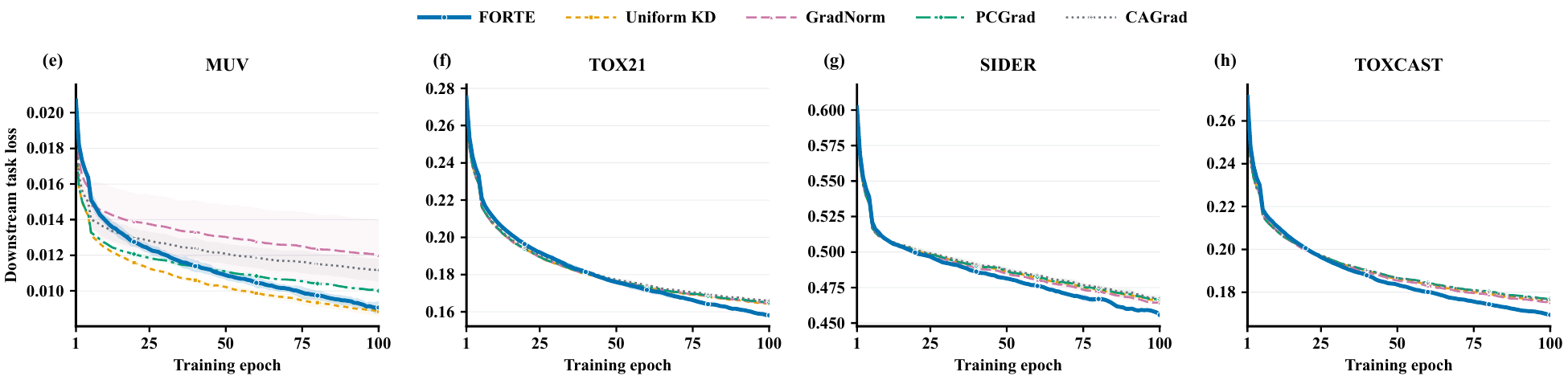}
\caption{Supervised training loss on (e) MUV, (f) Tox21, (g) SIDER, and (h) ToxCast over 100 epochs, shown as three-seed mean $\pm$ SD after five-epoch smoothing. FORTE attains the lowest final mean loss on Tox21, SIDER, and ToxCast, whereas Uniform KD is slightly lower on MUV.}\label{fig:loss-appendix}
\end{figure}

\begin{figure}[!htbp]\centering
\includegraphics[width=\linewidth]{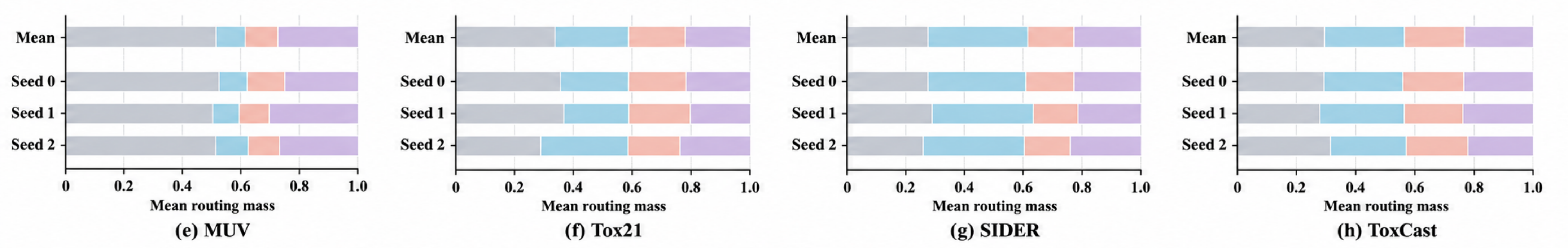}
\caption{(e)--(h) Mean and seed-wise routing masses assigned to Null, IEM, EDG, and SMI on MUV, Tox21, SIDER, and ToxCast, respectively, completing Figure~\ref{fig:routing-composition}. The null route receives a comparably large share on MUV, while the allocations are comparatively stable across seeds on SIDER and ToxCast.}\label{fig:routing-composition-appendix}
\end{figure}

Figure~\ref{fig:loss-appendix} completes the task-loss comparison in Section~\ref{sec:downstream-effectiveness} with results on MUV, Tox21, SIDER, and ToxCast. These plots show supervised training loss over the first 100 epochs.
\paragraph{Additional routing compositions.}
Figure~\ref{fig:routing-composition-appendix} completes Figure~\ref{fig:routing-composition} with the mean and seed-wise routing masses on MUV, Tox21, SIDER, and ToxCast.
\subsection{Teacher Availability and Routing Across Classification Tasks}
\label{sec:routing-coverage-appendix}

\begin{figure}[p]
    \centering
    \includegraphics[width=\textwidth,height=.85\textheight,keepaspectratio]{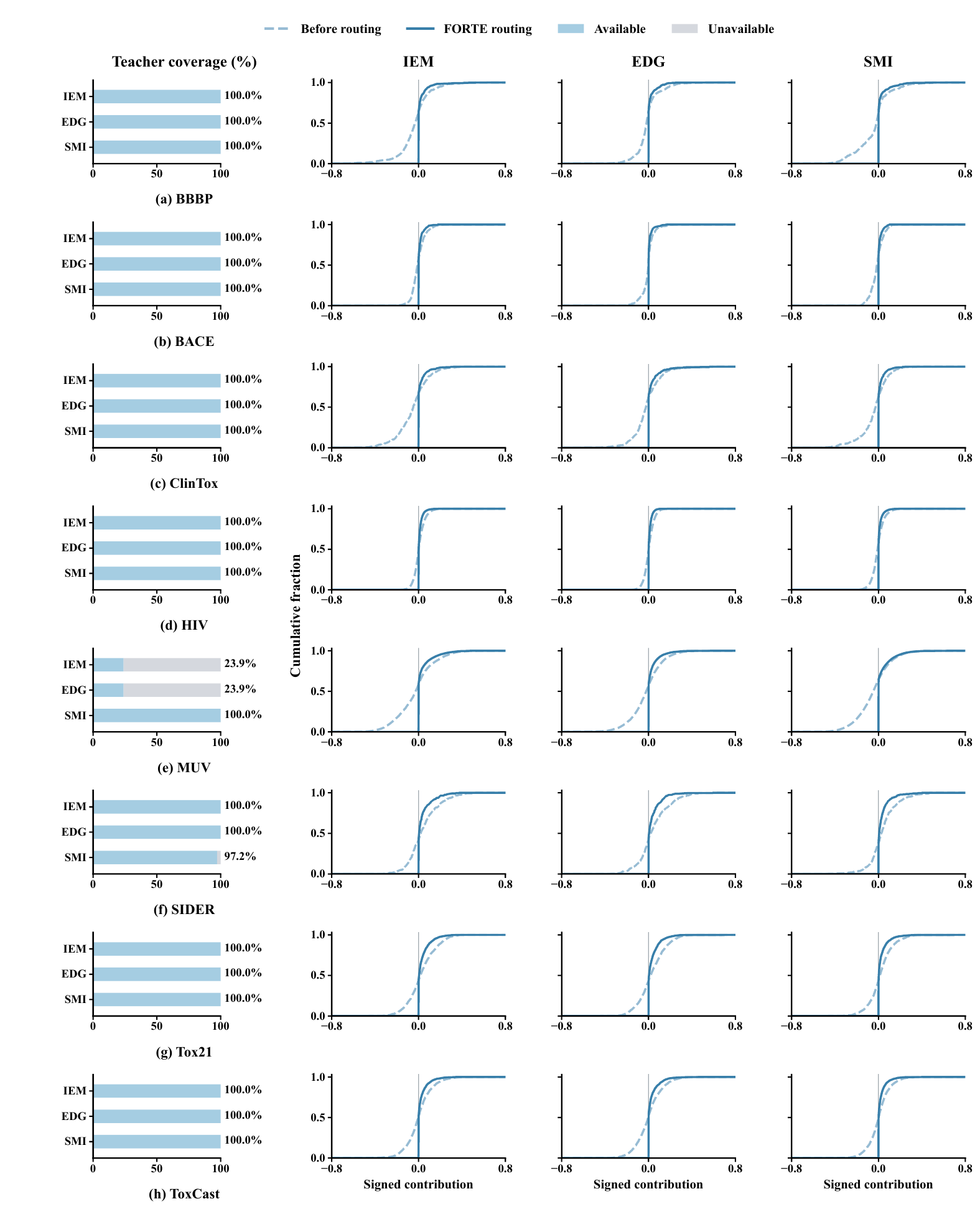}
    \caption{(a) BBBP, (b) BACE, (c) ClinTox, (d) HIV, (e) MUV,
    (f) SIDER, (g) Tox21, and (h) ToxCast: teacher coverage and empirical
    cumulative distributions of signed contributions before and after routing,
    pooled across three seeds and conditioned on teacher availability.
    FORTE removes negative contributions while retaining positive tails;
    gray coverage segments indicate unavailable teachers, most prominently on MUV.}
    \label{fig:routing-coverage-eight}
\end{figure}

To examine whether the routing behavior extends across classification tasks,
we compare teacher coverage and paired contributions before and after routing
on all eight datasets using the GIN validation diagnostics with seeds
0, 1, and 2. Figure~\ref{fig:routing-coverage-eight} separates availability from
the empirical cumulative distributions of available teacher contributions,
$q_{k,i}s_{k,i}$ before routing and $\pi_{k,i}q_{k,i}s_{k,i}$ after routing.
We observe negative contributions for every teacher on every dataset before
routing. After routing, these negative tails disappear, while positive
contributions remain in all 24 teacher--dataset combinations. The jump at zero
records suppressed contributions, whereas the remaining positive tail shows
that FORTE does not simply turn off all auxiliary supervision. The extent of
reweighting differs across datasets and teachers, consistent with conditioning
teacher influence on the downstream task rather than assigning fixed weights.

\paragraph{Missing teachers on MUV.}
MUV has substantially lower teacher coverage: IEM and EDG are each available
for only 23.9\% of the diagnostic molecules, whereas SMI covers 100\%.
We exclude unavailable observations from the contribution distributions
rather than replacing them with zeros. Among available MUV observations,
58.6\%, 56.9\%, and 64.0\% of the IEM, EDG, and SMI contributions are negative
before routing; all three negative fractions become zero after routing, while
each teacher retains a positive tail. Thus, the routing mechanism remains
operative when some modalities are missing. Separately, the downstream MUV
results in Table~\ref{tab:classification-rocauc} show that FORTE improves
ROC-AUC from 74.2 to 78.7 with GIN, from 68.3 to 77.1 with MolCLR, and from
78.3 to 79.4 with Mole-BERT. These benchmark gains complement the availability
diagnostic, although they do not isolate the causal effect of missing teachers.

\begin{experimentfindings}
Across all eight datasets, FORTE suppresses negative teacher contributions
while retaining positive auxiliary signals. On MUV, this selective routing
remains visible despite sparse IEM and EDG coverage, and the downstream
benchmark results show gains over all three corresponding students.
\end{experimentfindings}

\subsection{Extended Analysis of Task-Conditioned Routing}
\label{sec:routing-diagnostics-eight}

To examine how FORTE controls teacher influence at the molecular level,
we extend the routing analysis to all eight classification datasets using
the GIN validation checkpoints for seeds 0, 1, and 2.
The following figures track individual teacher contributions, their combined
task alignment, and the strength of retained auxiliary supervision.
All comparisons use matched observations from the same checkpoints.

\begin{figure}[!htbp]
    \centering
    \includegraphics[width=\textwidth]{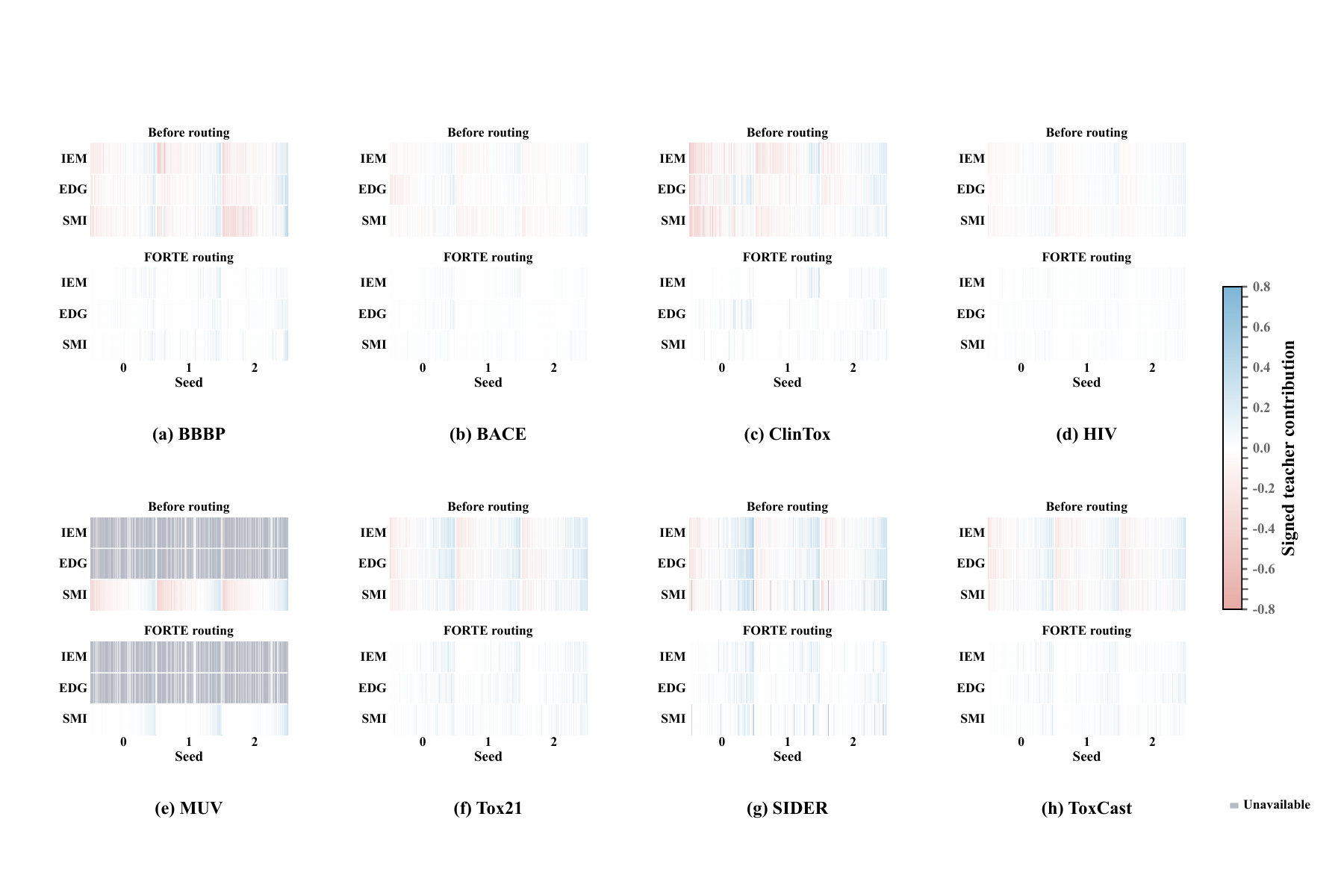}
    \caption{(a) BBBP, (b) BACE, (c) ClinTox, (d) HIV, (e) MUV,
    (f) Tox21, (g) SIDER, and (h) ToxCast: matched teacher contributions
    before and after routing, with columns grouped by seed and a shared
    signed color scale. Negative contributions disappear after routing
    while positive contributions remain molecule-dependent; gray entries
    denote unavailable teachers rather than suppressed signals.}
    \label{fig:teacher-contributions-eight}
\end{figure}

Figure~\ref{fig:teacher-contributions-eight} compares the signed contribution
$q_{k,i}s_{k,i}$ with its routed counterpart $\pi_{k,i}q_{k,i}s_{k,i}$,
keeping the molecule order fixed within each seed. Here $q_{k,i}$ is the calibrated teacher-to-task gradient norm ratio from Eq.~\eqref{eq:normalization}, $s_{k,i}$ is the teacher-to-task cosine similarity from Eq.~\eqref{eq:routing-evidence}, and $\pi_{k,i}$ is the final routing weight. Thus, $q_{k,i}s_{k,i}$ measures the teacher gradient's task-aligned component relative to the task-gradient norm, using the same teacher-first index order as the main text.
We observe both positive and negative contributions before routing, with
different patterns across molecules and teachers. After routing, negative
entries are suppressed to zero, while a subset of positive entries remains.
The retained pattern varies within each teacher row, showing that selection
operates at the molecule level rather than excluding a teacher globally.
Gray entries remain unavailable in both conditions and are distinct from
the zero contributions produced by routing.

\begin{figure}[!htbp]
    \centering
    \includegraphics[width=\textwidth]{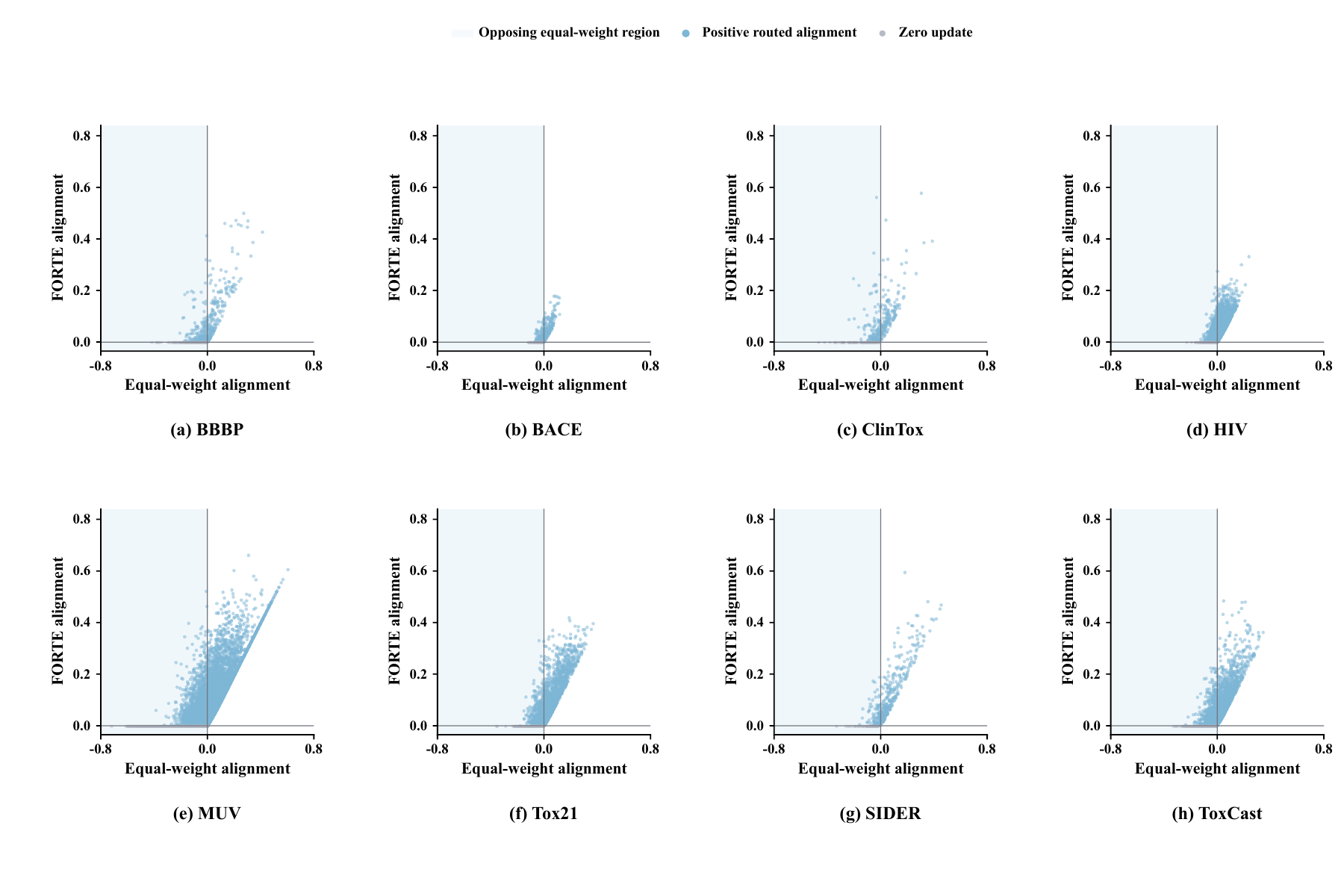}
    \caption{(a)--(h) show BBBP, BACE, ClinTox, HIV, MUV, Tox21, SIDER,
    and ToxCast, respectively, with equal-weight task-aligned components
    on the horizontal axis and FORTE components on the vertical axis.
    Observations in the shaded negative equal-weight region have positive
    or zero routed components, showing conflict suppression without
    uniformly discarding auxiliary supervision.}
    \label{fig:task-alignment-eight}
\end{figure}

Figure~\ref{fig:task-alignment-eight} shows whether this teacher-level
selection also resolves conflicts in the combined auxiliary signal.
The horizontal coordinate is the mean signed contribution over available
teachers under equal weighting, and the vertical coordinate is the sum of
routing-weighted contributions for the same molecule and checkpoint.
We observe negative equal-weight components on every dataset, whereas
all recorded routed components are nonnegative. Within the negative
horizontal region, some observations move to positive routed alignment
and others lie at zero. Thus, FORTE can retain compatible contributions
even when their equal-weight mixture opposes the task, while withholding
auxiliary updates when no eligible contribution remains.

\begin{figure}[!htbp]
    \centering
    \includegraphics[width=\textwidth]{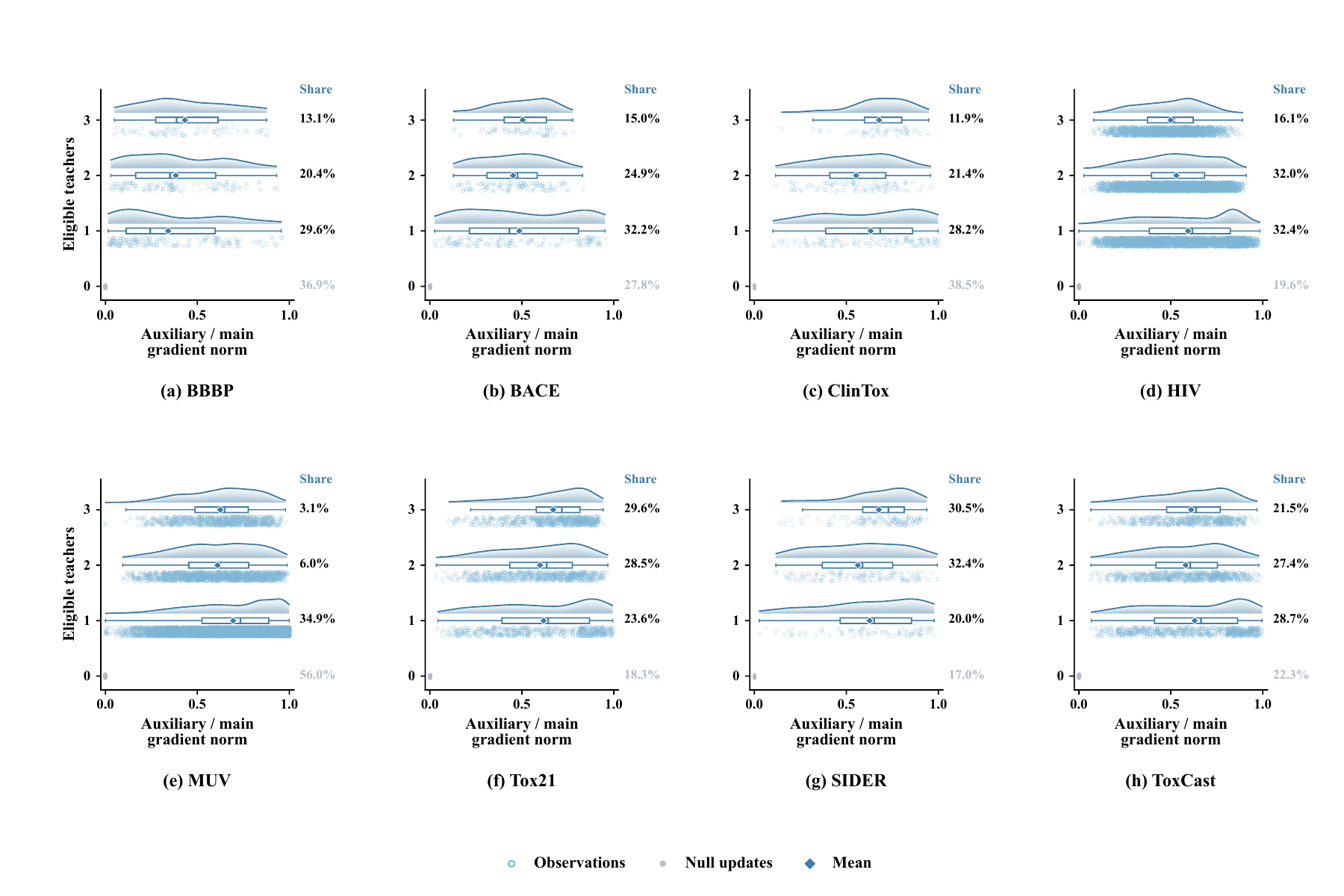}
    \caption{(a)--(h) show the auxiliary-to-main gradient norm ratio
    conditioned on eligible-teacher count for BBBP, BACE, ClinTox, HIV,
    MUV, Tox21, SIDER, and ToxCast, with group shares reported alongside
    the distributions. Zero-eligible observations receive no auxiliary
    update, while the remaining groups retain overlapping, nonzero
    strength distributions, including on MUV.}
    \label{fig:auxiliary-strength-eight}
\end{figure}

We next examine the retained auxiliary-to-main gradient norm ratio $U$
in Figure~\ref{fig:auxiliary-strength-eight}, grouping observations by
the number of available teachers with positive compatibility and evidence.
All zero-eligible observations have $U=0$, whereas the other groups retain
nonzero auxiliary strength. The recorded ratios remain below one across
all eight datasets. Their distributions overlap and do not increase
uniformly with teacher count, indicating that the number of eligible
teachers alone does not determine auxiliary influence. These are
conditional distributions within the diagnostic runs, not a controlled
teacher-count ablation.

\paragraph{Routing with incomplete teachers on MUV.}
MUV has the largest zero-eligible group (56.0\%), while 34.9\%, 6.0\%,
and 3.1\% of observations have one, two, and three eligible teachers,
respectively. Eligibility combines availability with compatibility and
evidence, so these shares should not be read as missing-modality rates.
Despite the sparse IEM and EDG coverage reported in
Section~\ref{sec:routing-coverage-appendix}, the one-eligible group retains
a median auxiliary-to-main norm ratio of 0.73.
We therefore observe selective abstention alongside substantial auxiliary
learning on the remaining observations, rather than a uniform collapse
of distillation on MUV. The separate MUV benchmark gains reported above
support the practical usefulness of FORTE, without attributing those gains
to missing-teacher handling alone.

\noindent\begin{minipage}{\textwidth}
\begin{experimentfindings}
Across eight datasets, FORTE removes task-opposing contributions while
retaining nonzero, task-aligned auxiliary updates. Its auxiliary influence
depends on the available evidence rather than teacher count alone;
on MUV, frequent abstention coexists with substantial retained supervision.
\end{experimentfindings}
\end{minipage}

\end{document}